\documentclass[11pt,a4paper]{article}
\usepackage{memdist_preprint}
\usepackage{booktabs}
\usepackage{pifont}
\usepackage{placeins}
\usepackage{amsmath}
\usepackage{graphicx}
\usepackage{multirow}
\usepackage{amssymb,amsthm}
\usepackage{float}
\usepackage{algorithm}
\usepackage{algpseudocode}
\newtheorem{mdtheorem}{Theorem}[section]
\newtheorem{mdproposition}[mdtheorem]{Proposition}
\newtheorem{mdlemma}[mdtheorem]{Lemma}
\usepackage{amsfonts,bm}
\renewcommand{\eqref}[1]{\textup{(\ref{#1})}}

\usepackage[pdfusetitle]{hyperref}
\usepackage{url}
\hypersetup{colorlinks=true,allcolors=mdLink}

\title{MemDist: Memory-Guided Self-Distillation for%
\texorpdfstring{\\}{ }%
Recursive Agentic Post-Training}
\renewcommand{\mdGap}{\hspace{0.54em}}%
\author{%
  \mdName{Shengtao Zhang}{1,6}\mdGap
  \mdName{Jiaqian Wang}{2}\mdGap
  \mdName{Ruiwen Zhou}{3}\mdGap
  \mdName{Haokai Zhang}{4}\mdGap
  \mdName{Zimeng Chen}{1}\mdGap
  \mdName{Junwei Liao}{1,5}\mdGap
  \mdName{Wenjun Xiong}{1}\mdRow
  \mdName{Haoting Shi}{1}\mdGap
  \mdName{Albert Meng}{6}\mdGap
  \mdName{Bingning Wang}{6,*}\mdGap
  \mdName{Weinan Zhang}{1}\mdGap
  \mdName{Jun Wang}{7}\mdGap
  \mdName{Ying Wen}{1,5}\mdGap
  \mdName{Muning Wen}{1,\textdagger}%
}
\newcommand{\mdAffiliations}{%
  \mdInst{1}{Shanghai Jiao Tong University}\quad
  \mdInst{2}{Xidian University}\quad
  \mdInst{3}{National University of Singapore}\quad
  \mdInst{4}{Zhejiang University}\par
  \mdInst{5}{Shanghai Innovation Institute}\quad
  \mdInst{6}{WeChat, Tencent}\quad
  \mdInst{7}{University College London}%
}
\newcommand{\mdRoles}{%
  \mdMark{*}\,Project leader in WeChat, Tencent\hfill
  \mdMark{\textdagger}\,Corresponding author
  (\href{mailto:muningwen@sjtu.edu.cn}{muningwen@sjtu.edu.cn})%
}
\begin{document}

\begingroup
\renewcommand{\footnoterule}{%
  \kern-4.5pt{\color{mdRule}\hrule height .4pt}\kern4.1pt}
\maketitle

\begin{abstract}
Enabling agents to improve continuously through environmental interaction remains a central challenge. Existing efforts largely follow two paradigms. Training-free \emph{recursive self-improvement} methods reuse external memory to improve performance, but remain bounded by the capabilities of the frozen model. Instead, \emph{agentic post-training} updates model weights, typically through rejection-sampling fine-tuning or online reinforcement learning,
yet its exploration remains unguided, and online updates are costly and often unstable. At the intersection of these two paradigms, \emph{recursive agentic post-training} combines experience-guided exploration with iterative weight updates, but existing methods often rely on external experts, distill trajectories indiscriminately, and incur heavy training costs. To address these limitations, we propose \textbf{MemDist}, a \textbf{Mem}ory-guided Self-\textbf{Dist}illation framework that internalizes the agent's own experience into its weights autonomously, selectively, and efficiently. Specifically, each MemDist iteration has three steps. In \emph{Discovery}, the frozen parent model accumulates a memory bank and then serves as a memory-assisted teacher with retrieved memories. In \emph{Selection}, we only retain  \emph{advantage trajectories}, i.e., teacher trajectories on tasks where the teacher outperforms the parent. In \emph{Distillation}, retrieved memories are removed from these trajectories, and a memory-free student is trained on them via offline supervised fine-tuning and replaces the parent only if it passes validation. Theoretically, we show that the selection step favors higher returns among valid teacher trajectories and clarify when a memory-free student can surpass its memory-assisted teacher in the distillation step. MemDist consistently outperforms the strongest baseline by 7.9--9.9 percentage points in average test success rate on ALFWorld, WebShop, ScienceWorld, and AutomationBench with three Qwen3.5 models (9B, 27B, and 35B-A3B). Across the four benchmarks, it uses 50--74\% fewer total GPU-hours than GRPO and 61--76\% fewer than SEED, with larger aggregate savings at 27B than at 9B.
\hfill\mbox{\textsf{\bfseries\color{mdInk}Project page}\enspace\url{https://ssttzhang.github.io/MemDist/}}
\end{abstract}

\begingroup
\setlength{\intextsep}{5pt}
\setlength{\intextsep}{2.5pt}
\captionsetup{skip=3pt,font={small,stretch=0.90}}
\begin{figure}[H]
\centering
\includegraphics[width=\linewidth]{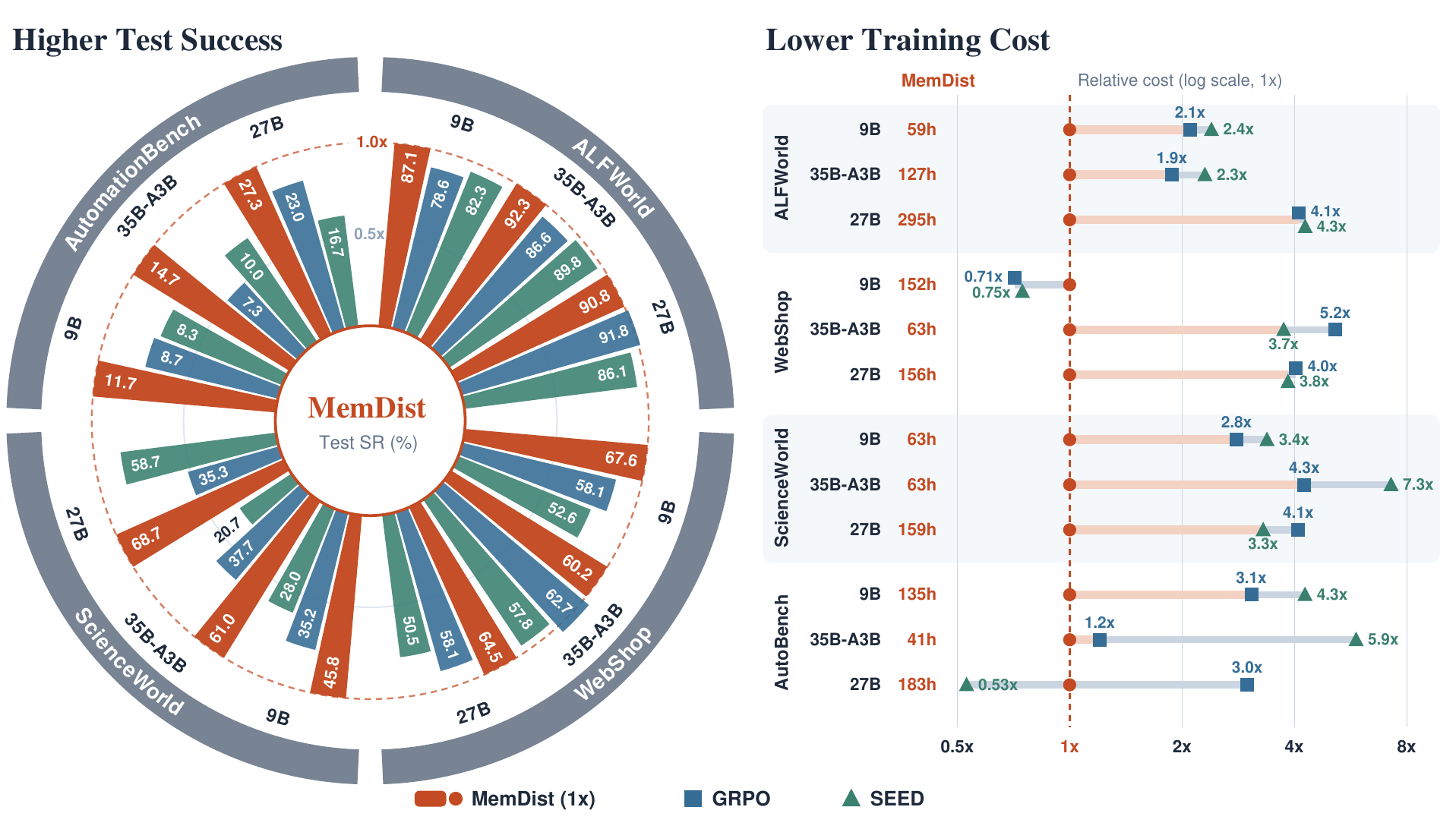}
\caption{\textbf{Test success rate (SR, left) and GPU-hours (right).} MemDist achieves higher SR at lower cost in 19 of 24 comparisons with GRPO and SEED. Petal lengths and cost ratios are relative to MemDist. On WebShop-9B, MemDist runs all 10 rounds and beats GRPO by 9.48 points at higher cost. On \mbox{AutomationBench-27B}, SEED peaks on Valid at its first checkpoint (step~5) and ties Base on Test (16.67\%).}
\label{fig:teaser}
\end{figure}

\endgroup
\clearpage
\endgroup

\section{Introduction}
\label{sec:introduction}

\begin{figure}[!htbp]
\centering
\includegraphics[width=\linewidth]{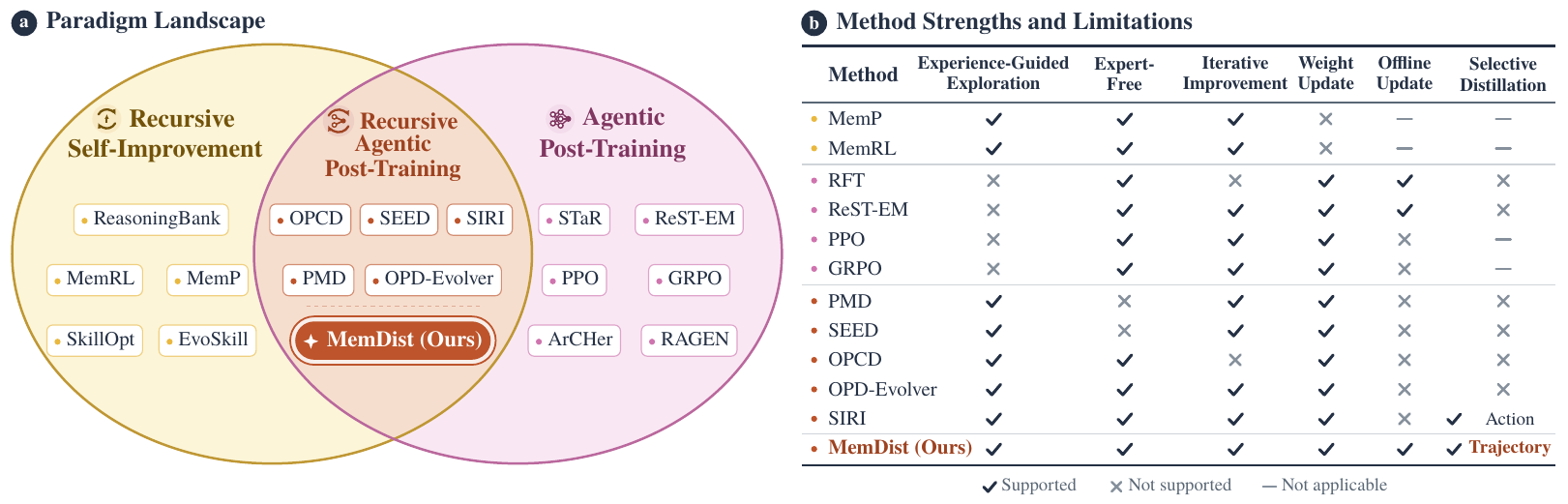}
\caption{\textbf{Paradigm landscape and method comparison.} \textbf{(a)}~Recursive agentic post-training lies at the intersection of recursive self-improvement (reuses external memory while keeping weights frozen) and agentic post-training (updates weights through trial and error). \textbf{(b)}~The six dimensions describe the original methods. We use the same backbone for all methods in our experiments (Section~\ref{sec:exp_setup}).}
\label{fig:para_overview}
\end{figure}

A central challenge in building capable agents is enabling them to improve continuously through interaction with environments~\citep{silver2025era,gao2025selfevolving,wang2024agentsurvey}. Existing efforts largely follow two distinct yet overlapping paradigms (Figure~\ref{fig:para_overview}a): \emph{recursive self-improvement} and \emph{agentic post-training}. Training-free recursive self-improvement methods accumulate and reuse an external memory or skill bank~\citep{ouyang2025reasoningbank,zhang2026memrl,zhang2026spatial,yang2026skillopt,alzubi2026evoskill}; because the model's weights stay frozen, their gains remain bounded by its intrinsic capabilities. Agentic post-training instead updates the weights, typically through rejection-sampling fine-tuning~\citep{singh2023restem,yuan2023rft,zelikman2022star} or online reinforcement learning (RL) such as PPO~\citep{schulman2017ppo} and GRPO~\citep{shao2024deepseekmath}. However, both explore through unguided trial-and-error: when rewards are sparse, successful trajectories are rare, and exploration is inefficient. Each also has its own drawback. Rejection-sampling fine-tuning trains the model on successful trajectories, including those on tasks the model already solves~\citep{singh2023restem}, so some updates may reinforce behavior the model has already mastered. Online RL repeatedly alternates between rollouts and weight updates, which is computationally expensive and often unstable on agentic tasks~\citep{zhou2024archer,wang2025ragen,wang2026ragen2}.

At the intersection of these two paradigms lies what we term \emph{recursive agentic post-training}: methods that iteratively use accumulated experience to guide exploration and update the weights, so that the agent internalizes what it has discovered rather than merely retrieving it~\citep{ye2026opcd,he2026siri,zhang2026opdevolver,liu2026pmd,wu2026seed}. However, these methods address the limitations above only partially (Figure~\ref{fig:para_overview}b): many still rely on external experts for guidance, update the weights online and thus inherit the cost of online RL, or distill trajectories indiscriminately, including those on tasks the model already solves without experience. We therefore ask: \emph{how can an agent internalize its own experience into its weights autonomously, selectively, and efficiently?}

To answer this question, we propose \textbf{MemDist}, a \textbf{Mem}ory-guided Self-\textbf{Dist}illation framework that internalizes an agent's discovered experience into its weights autonomously, selectively, and efficiently. Specifically, each MemDist iteration consists of three steps. In the \emph{Discovery} step, the frozen \emph{parent} interacts with the environment to accumulate and then reuse an external memory bank, improving exploration efficiency via in-context learning. Equipped with this memory bank, the same frozen model serves as its own \emph{teacher} without relying on any external expert. In the \emph{Selection} step, we retain only \emph{advantage trajectories}---teacher trajectories that achieve a higher return than the parent on the same task---to filter out already-solved tasks, focusing updates on genuine improvements. In the \emph{Distillation} step, the \emph{student} initialized from the parent learns from these selected trajectories via offline Supervised Fine-Tuning (SFT). Because distillation is performed offline, rollouts and weight updates alternate only once per iteration rather than at every gradient step. Only a student that passes validation replaces the parent. The memory bank carries over to the next iteration. Exact imitation of the teacher's full trajectory distribution reproduces its expected return. Selection instead favors higher returns among valid trajectories (Proposition~\ref{prop:md_tilt}) and clarifies when the memory-free student can surpass its~memory-assisted~teacher~(Theorem~\ref{thm:md_selection_transfer}).

We evaluate MemDist on four agentic benchmarks, ALFWorld~\citep{shridhar2021alfworld}, WebShop~\citep{yao2022webshop}, ScienceWorld~\citep{wang2022scienceworld}, and AutomationBench~\citep{shepard2026automationbench}, with three Qwen3.5 models (9B, 27B, and 35B-A3B). Across the three models, MemDist outperforms the strongest baseline by 7.9--9.9 percentage points in average test success rate, while using 50--74\% fewer total GPU-hours than GRPO and 61--76\% fewer than SEED (Figure~\ref{fig:teaser}). From 9B to 27B, total GPU-hours across the four benchmarks rise $3.70\times$ for GRPO and $2.38\times$ for SEED, compared with $1.94\times$ for MemDist. Consistent with our analysis, the memory-free student achieves a higher validation success rate than its memory-assisted teacher in 30 of 38 accepted updates (Section~\ref{sec:exp_analysis}).

\noindent\textbf{Contributions.}
\begin{itemize}
\setlength{\itemsep}{1pt}
\item We propose \textbf{MemDist}, a memory-guided self-distillation framework for recursive agentic post-training. Unlike existing methods, it requires no external expert, distills only advantage trajectories, and updates weights entirely offline (Figure~\ref{fig:para_overview}b); its discovery and distillation modules are also interchangeable (Section~\ref{sec:exp_ablation}).
\item We show that selection gives higher-return valid trajectories at least as much relative weight as lower-return ones (Proposition~\ref{prop:md_tilt}), and we characterize when a memory-free student can surpass its~memory-assisted~teacher~(Theorem~\ref{thm:md_selection_transfer}).
\item Across four agentic benchmarks and three model scales, MemDist achieves the highest average Test SR on every backbone while using fewer total GPU-hours than GRPO and SEED, with larger aggregate savings at 27B than at 9B. Ablations on ALFWorld-9B quantify the gains from memory-guided exploration, trajectory selection, and offline distillation.
\end{itemize}

\section{Related Work}
\label{sec:related_work}

\paragraph{Training-Free Recursive Self-Improvement (RSI).}
Training-free RSI methods improve agents by interacting with the environment without updating model weights, progressing from reflections and cross-task insights~\citep{shinn2023reflexion,zhao2023expel} to structured procedural, episodic, and strategy memories~\citep{wang2024awm,xu2025amem,fang2025memp,ouyang2025reasoningbank}. Recent work further improves retrieval and adaptation via utility-guided memory selection, learned memory management, and iterative skill evolution~\citep{zhang2026memrl,zhang2026memskill,wu2026automem,yang2026skillopt,alzubi2026evoskill}. Because base weights remain frozen (or only auxiliary managers are trained), inference-time gains stay bounded by the model's fixed intrinsic capability. MemDist instead treats training-free RSI as a modular discovery engine and selectively distills its experience into model weights.

\paragraph{Agentic Post-Training.}
Agentic post-training directly improves a model's intrinsic capabilities by updating its weights through rejection-sampling fine-tuning (RFT) or online reinforcement learning (RL). RFT methods fine-tune directly on sampled successful trajectories through iterative resample-and-fine-tune loops~\citep{zelikman2022star,singh2023restem} or single-round rejection sampling~\citep{yuan2023rft}. In parallel, online RL evolved from general policy-gradient and group-relative algorithms~\citep{schulman2017ppo,shao2024deepseekmath} to multi-turn RL frameworks designed for long-horizon credit assignment and stable training across interactive trajectories~\citep{zhou2024archer,wang2025ragen,wang2026ragen2}. However, unguided rollouts suffer from inefficient exploration and sparse rewards; RFT can retain solutions to already-solved tasks, and online RL incurs heavy overhead from repeatedly sampling fresh rollouts and updating weights online. By contrast, MemDist replaces unguided exploration with memory-guided discovery, filters for \emph{advantage trajectories} instead of selecting by success alone or relying on a learned value critic, and trains via offline SFT to avoid the heavy compute overhead of online RL.

\paragraph{Recursive Agentic Post-Training (RAPT).}
At the intersection of both paradigms, recent work internalizes external guidance, skills, or memory into model weights. One line conditions a teacher on privileged context---such as human-written hints~\citep{alakuijala2025memento}, extra context~\citep{ye2026opcd}, hindsight skills~\citep{wang2026skillsd,wu2026seed}, or outcome-verified continuations~\citep{xia2026ovcsd}---and typically matches its predictions via online token-level distillation, sometimes jointly with online RL~\citep{wang2026skillsd,wu2026seed}. Closer to our setting, a second line co-evolves memory or skills with the weights, by distilling procedural memory~\citep{liu2026pmd} or combining memory with hybrid on- and off-policy RL~\citep{liu2026empo2} or on-policy distillation~\citep{zhang2026opdevolver}. However, these methods still rely on external experts such as human hints or stronger models, incur heavy compute from online distillation and RL loops, or distill indiscriminately, including on tasks the model already solves without experience. \citet{ibrahim2025rag} use retrieved hints from GPT-4o to guide a teacher, then train a student on successful or high-scoring trajectories with the hints removed. SIRI~\citep{he2026siri} distills actions during online RL only when retrieved skills improve the mean return on a task. MemDist uses offline SFT on \emph{advantage trajectories}, keeping only the first valid memory-guided trajectory per task that beats the parent's unaided attempt and meets the return threshold (Section~\ref{sec:md_acquisition}).

\paragraph{Active Learning and Selective Data Selection.}
Conceptually, MemDist also connects to pool-based active learning~\citep{settles2009active,ren2021survey} and selective data curation for LLM post-training.
Recent methods apply active selection to identify uncertain prompts for chain-of-thought annotation~\citep{diao2024active}, query informative comparisons in preference learning~\citep{muldrew2024active}, or select subsets from static instruction datasets for SFT~\citep{xia2024less,liu2024deita}.
MemDist shares the core principle of concentrating supervision on unresolved tasks, yet differs in two key ways: unlike classical active learning and active preference optimization, it requires no human oracle or external annotator---the frozen model's own memory-assisted teacher self-labels advantage trajectories via environmental feedback; and unlike static SFT curation, it actively uses external memory during \emph{Discovery} to solve hard, sparse-reward tasks before distilling them offline.

\section{Method}
\label{sec:method}
\label{sec:md_method}
\newtheorem{mdcorollary}[mdtheorem]{Corollary}

\begin{figure}[!htbp]
\centering
\includegraphics[width=\linewidth]{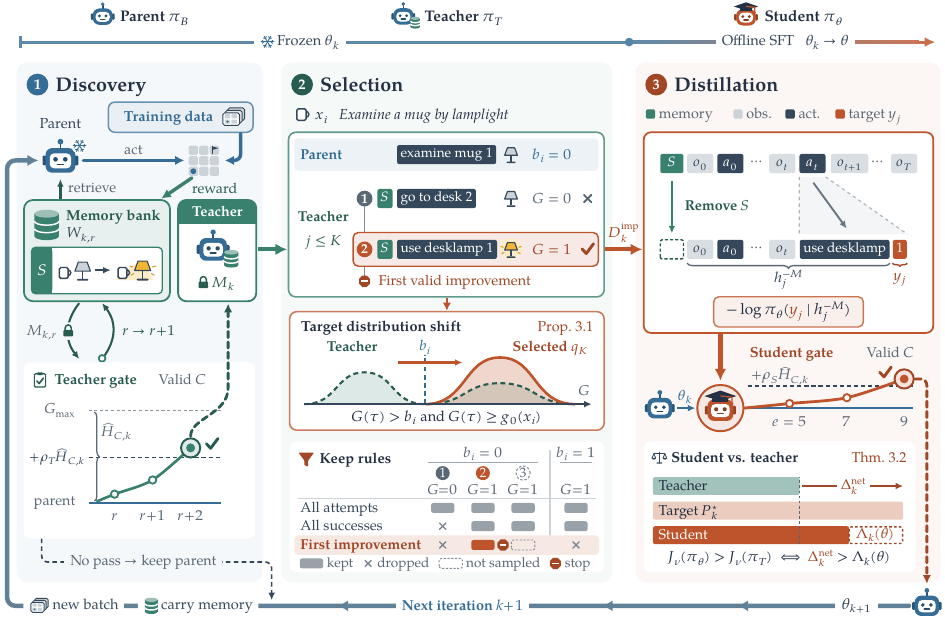}
\caption{MemDist overview. With its weights fixed, the parent builds memory from feedback and becomes its own teacher once memory improves its validation score by the required margin. For each task, we keep the first valid teacher trajectory that beats the parent and meets the return threshold. The student learns without memory. If it improves on the parent by the required margin, it becomes the next parent. We carry the memory into the next iteration.}
\label{fig:md_overview}
\end{figure}

MemDist is a memory-guided self-distillation framework for recursive agentic post-training: it turns self-discovered experience into weights by selectively distilling \emph{advantage trajectories} offline. As illustrated in Figure~\ref{fig:md_overview}, each outer iteration proceeds in three steps: \textbf{Discovery} builds external memory at fixed weights to guide exploration and turns the same frozen model into a memory-assisted teacher; \textbf{Selection} retains only the first valid advantage trajectory per task that outperforms the parent's attempt, shifting the target distribution toward higher returns; and \textbf{Distillation} trains a memory-free student via offline SFT on those trajectories with retrieved memories stripped. Complete pseudocode and implementation details appear in Appendix~\ref{app:method_details}.

\subsection{Setting and Goal}
\label{sec:md_setting}

We model multi-turn agent interaction as a family of finite-horizon partially observable Markov decision processes (POMDPs) indexed by tasks $x \in \mathcal{X}$ drawn from a task distribution $\nu$ over the task space $\mathcal{X}$.
Each task $x$ specifies a POMDP $(\mathcal{S}, \mathcal{A}, \mathcal{O}, \mathcal{T}_x, \Omega_x, G)$, with latent state space $\mathcal{S}$, token-sequence action space $\mathcal{A}$ (including episode termination), observation space $\mathcal{O}$, task-specific state dynamics $\mathcal{T}_x$ and observation model $\Omega_x$, and bounded trajectory return $G(\tau)\in[G_{\min},G_{\max}]$.
Because latent states are unobserved, the agent conditions on its interaction history $h_t$, initialized as $h_0=(x,o_0)$ with initial observation $o_0$.
At turn $t$, a history-dependent policy $\pi(a_t\mid h_t)$ outputs an action $a_t\in\mathcal{A}$, receives the next observation $o_{t+1}\in\mathcal{O}$, and updates $h_{t+1}=(h_t,a_t,o_{t+1})$.
This public history excludes the teacher's retrieved memories.
Terminating after $T$ turns yields a trajectory $\tau=(x,o_0,a_0,\ldots,a_{T-1},o_T)$.
Marginalizing over latent states, $\pi$ and $(\mathcal{T}_x,\Omega_x)$ induce a trajectory distribution $P_\pi(\cdot\mid x)$ (Appendix~\ref{app:md_setting}), with expected return $J_\nu(\pi)=\mathbb{E}_{x\sim\nu,\,\tau\sim P_\pi(\cdot\mid x)}[G(\tau)]$.
We collect experience on training tasks, select models on a validation set $C$, and reserve test tasks for final evaluation.

\newpage
\begingroup
\setlength{\parskip}{3pt plus 1pt minus 1pt}
In each iteration $k$, the same model takes on three roles.

\begin{enumerate}
\setlength{\itemsep}{1pt}
\setlength{\parsep}{1pt}
\item \textbf{Parent} ($\pi_B$): the current memory-free model with frozen parameters $\theta_k$.
\item \textbf{Teacher} ($\pi_T$): the same frozen model augmented with a read-only snapshot of its memory.
\item \textbf{Student} ($\pi_\theta$): a memory-free policy initialized from the parent ($\theta=\theta_k$) and updated via offline SFT on the advantage trajectories selected in iteration $k$.
\end{enumerate}

We can now separate the student's gain over the parent into two parts.
\begin{equation}
\underbrace{J_\nu(\pi_\theta)-J_\nu(\pi_B)}_{\text{memory-free student gain}}
=\underbrace{J_\nu(\pi_T)-J_\nu(\pi_B)}_{\text{memory-assisted teacher gain}}
+\underbrace{J_\nu(\pi_\theta)-J_\nu(\pi_T)}_{\text{teacher-to-student distillation}}.
\label{eq:md_gain}
\end{equation}
The first term measures how much the teacher gains by using memory. The second measures how the student's return differs from the teacher's after distillation. If the student exactly reproduced the teacher's trajectory distribution, the two would have the same expected return. MemDist trains the student only on the teacher's improvements over the parent. This gives the student a chance to outperform its teacher even without memory.

\subsection{Step 1 --- Discovery}
\label{sec:md_discovery}

During discovery, the parent interacts with the environment while its weights $\theta_k$ stay fixed. In round $r$, a memory routine $\mathcal D$ uses feedback from a batch of training tasks $B_{k,r}$ to update the memory from $W_{k,r-1}$ to $W_{k,r}$. By default, MemRL~\citep{zhang2026memrl} stores reflections on past attempts and retrieves them by relevance and utility (Appendix~\ref{app:memrl_discovery}).

\newpage
\setlength{\abovedisplayskip}{5pt plus 1pt minus 2pt}
\setlength{\belowdisplayskip}{5pt plus 1pt minus 2pt}
At each checkpoint, we save a read-only memory snapshot $M_{k,r}$. Let $R_{k,r}(S\mid h,M_{k,r})$ be the probability of a hint $S$ given the public history $h$. The candidate teacher acts on $h\oplus S$, the history augmented with the hint. Averaging over hints gives
\begin{equation}
\pi_{T,r}(a\mid h)
=\sum_S R_{k,r}(S\mid h,M_{k,r})\,\pi_B(a\mid h\oplus S).
\label{eq:md_teacher}
\end{equation}
We compare the teacher and parent on the same validation set $C$. Let $\widehat J_C$ denote the validation score and $\widehat H_{C,k}$ the gap between the parent's score and the maximum possible score. We accept the first snapshot that closes at least a fraction $\rho_T$ of this gap,
\begin{equation}
\widehat J_C(\pi_{T,r})-\widehat J_C(\pi_B)
\geq\rho_T\widehat H_{C,k},\qquad \rho_T\in(0,1].
\label{eq:md_teacher_gate}
\end{equation}
We use the first teacher $\pi_T$ that qualifies and its memory $M_k$. If none qualifies, we skip SFT.

\subsection{Step 2 --- Selection}
\label{sec:md_acquisition}

\paragraph{First-improvement sampling.} On task $x_i$, the parent makes one unaided attempt $\tau_i^B$ with return $b_i=G(\tau_i^B)$. The teacher has up to $K$ attempts to beat $b_i$ and meet the threshold $g_0(x_i)$. A teacher attempt $\bar\tau$ is valid if it uses memory and its trajectory $\tau$ contains at least one action we can supervise without the memory (Appendix~\ref{app:md_setting}). The set of \emph{advantage trajectories} is
\begin{equation}
E_{x,b}=\{\bar\tau:\mathrm{valid}(\bar\tau)=1,\ G(\tau)>b,\ G(\tau)\geq g_0(x)\}.
\label{eq:md_event}
\end{equation}
We keep the trajectory from the teacher's first qualifying attempt $\bar\tau^T_{i,j_i^\star}$,
\begin{equation}
j_i^\star=\min\{j\leq K:\bar\tau_{i,j}^T\in E_{x_i,b_i}\},\qquad
D_k^{\mathrm{imp}}=\{(x_i,b_i,\tau_{i,j_i^\star}^T):j_i^\star\text{ exists}\}.
\label{eq:md_first_hit}
\end{equation}
\paragraph{Task coverage and sampling cost.} For a fixed task $x$, we sample the parent and teacher attempts independently. Let $\bar P_T$ denote the distribution of teacher attempts. Each attempt qualifies with probability $p_T(x,b)=\bar P_T(E_{x,b}\mid x)$. For the rule in Equation~\eqref{eq:md_first_hit}, the probability $\alpha_K$ of retaining a trajectory and the expected number $w_K$ of attempts are
\begin{equation}
\alpha_K(x,b)=1-(1-p_T(x,b))^K,\qquad
w_K(x,b)=\sum_{j=0}^{K-1}(1-p_T(x,b))^j .
\label{eq:md_retention}
\end{equation}
For $K>1$, a teacher that finds improvements more often covers more tasks and needs fewer retries. Averaging over the parent's return $b\sim\rho_k(\cdot\mid x)$ gives the probability $a_K(x)=\mathbb E_b[\alpha_K(x,b)]$ that task $x$ supplies a training example. On binary tasks with $g_0=1$, we keep an example only if the parent fails and the teacher finds a valid solution. Thus
\begin{equation}
a_K(x)=\underbrace{(1-p_B(x))}_{\text{parent fails}}\,
\underbrace{\big[1-(1-p_T^v(x))^K\big]}_{\text{teacher finds a valid success}},
\label{eq:md_binary_task}
\end{equation}
where $p_B(x)$ is the parent's success probability and $p_T^v(x)$ is the probability that a single teacher attempt yields a valid success. MemDist therefore favors tasks that the parent often fails but the teacher can solve with memory.

\paragraph{Selection within a task.} For a task with $a_K(x)>0$, let $\bar q_K$ denote the distribution of retained attempts and $q_K$ the distribution of their trajectories after memory removal. To exclude invalid attempts, set $\widetilde G=G$ for valid attempts and $\widetilde G=G_{\min}$ otherwise.

\begin{mdproposition}[Return-based reweighting of teacher trajectories]
\label{prop:md_tilt}
For each covered task $x$ with $a_K(x)>0$, the rule in Equation~\eqref{eq:md_first_hit} gives
\begin{equation}
\bar q_K(\bar\tau\mid x)
=\frac{\bar P_T(\bar\tau\mid x)\,\omega_{K,x}(\widetilde G)}{a_K(x)},
\quad
\omega_{K,x}(g)
=\mathbf 1\{g\geq g_0(x)\}\,\mathbb E_b\bigl[\mathbf 1\{b<g\}\,w_K(x,b)\bigr].
\label{eq:md_tilt}
\end{equation}
Since $\omega_{K,x}$ is nondecreasing, the selected target matches or exceeds the teacher's validity-adjusted expected return, $\mathbb E_{q_K}[G\mid x]\geq\mathbb E_{\bar P_T}[\widetilde G\mid x]$.
\end{mdproposition}
\endgroup

A trajectory with a higher return can beat more of the parent's possible attempts. When tasks award partial credit, selection can therefore favor better solutions to the same task. On binary tasks, all valid successes receive equal weight. More attempts can cover more tasks without changing which successful solutions are most likely on a given task (Appendices~\ref{app:md_tilt} and~\ref{app:md_budget}).

\subsection{Step 3 --- Distillation}
\label{sec:md_learning}

\paragraph{Memory-free SFT.} We remove memory from $D_k^{\mathrm{imp}}$ and train the student offline from the parent's weights $\theta_k$. Let $\mathcal I(\tau)$ index the supervised assistant tokens in $\tau$ and let $h_j^{-M}$ be the prefix of token $y_j$ after memory removal. The SFT loss is
\begin{equation}
\mathcal L_k(\theta)
=-\frac{1}{Z_k}\sum_{(x,b,\tau)\in D_k^{\mathrm{imp}}}
\sum_{j\in\mathcal I(\tau)}\log\pi_\theta(y_j\mid h_j^{-M}),
\qquad Z_k=\sum_{(x,b,\tau)\in D_k^{\mathrm{imp}}}|\mathcal I(\tau)|.
\label{eq:md_sft}
\end{equation}
The student learns to reproduce the selected actions from the public history alone. With full supervision and equal trajectory weights, minimizing the expected loss minimizes the forward KL divergence from $q_K$ to the student's trajectory distribution (Appendix~\ref{app:md_projection}).

\paragraph{Student return and transfer gap.} Proposition~\ref{prop:md_tilt} compares trajectories within a task. We evaluate the student on all tasks, including those that never yield a training example. We therefore define a reference distribution $P_k^\star$ that follows $q_K$ when $a_K(x)>0$ and the parent $P_{\pi_B}$ otherwise. Its mean return $J_\nu(P_k^\star)$ gives us a common target. We first compare this target with the teacher's return, then examine how closely the student matches it.

\begin{mdtheorem}[Student return decomposition and transfer error bound]
\label{thm:md_selection_transfer}
For any student evaluated under the same task distribution and environment,
\begin{equation}
J_\nu(\pi_\theta)-J_\nu(\pi_B)
=\underbrace{J_\nu(\pi_T)-J_\nu(\pi_B)}_{\text{Discovery}}
+\underbrace{\Delta_k^{\mathrm{net}}}_{\text{Selection}}
-\underbrace{\Lambda_k(\theta)}_{\text{Distillation}},
\label{eq:md_selection_transfer}
\end{equation}
where the \emph{net selection gain} and the \emph{transfer gap} are
\begin{equation}
\Delta_k^{\mathrm{net}}=J_\nu(P_k^\star)-J_\nu(\pi_T),\qquad
\Lambda_k(\theta)=J_\nu(P_k^\star)-J_\nu(\pi_\theta).
\label{eq:md_transfer_terms}
\end{equation}
Let $d_k(\theta)$ be the mean total variation distance between $P_k^\star$ and $P_{\pi_\theta}$ over tasks $x\sim\nu$. The transfer gap satisfies $|\Lambda_k(\theta)|\leq (G_{\max}-G_{\min})d_k(\theta)$, giving the lower bound
\begin{equation}
J_\nu(\pi_\theta)-J_\nu(\pi_T)
=\Delta_k^{\mathrm{net}}-\Lambda_k(\theta)
\geq\Delta_k^{\mathrm{net}}-(G_{\max}-G_{\min})\,d_k(\theta).
\label{eq:md_student_teacher}
\end{equation}
\end{mdtheorem}

The student surpasses the teacher if and only if $\Delta_k^{\mathrm{net}}>\Lambda_k(\theta)$. When selection raises the target return above the teacher's, the student need only retain part of that gain.

\paragraph{Action values under selection.}
Selecting whole trajectories changes which actions the student learns to take. Consider a binary task with $g_0=1$ where every successful attempt is valid. At a history $h$ in the selected trajectories, the teacher succeeds with probability $V_T(h)$. If it takes action $a$ and then follows its usual policy, it succeeds with probability $Q_T(h,a)$. Selection favors actions with higher $Q_T(h,a)$~\citep{russo2026success}. If we draw one action from the selected trajectories at $h$ and let the teacher finish, the gain in success probability over the teacher's usual choice is
\begin{equation}
A_K(h)=\frac{\operatorname{Var}_{a\sim\pi_T(\cdot\mid h)}[Q_T(h,a)]}{V_T(h)} .
\label{eq:md_binary_action}
\end{equation}
The gain is zero when all actions are equally likely to succeed. To compare the two policies over a full episode, we sum these gains along the student's own trajectories. The student surpasses the teacher if the expected total gain exceeds the expected loss from imitation errors (Appendix~\ref{app:md_action_values}).

\paragraph{Student acceptance.}

Although the student can surpass the teacher, our goal in each iteration is to improve on the parent. We evaluate the student without memory on $C$ at scheduled epochs $e$ and accept the first checkpoint $\theta_k^{(e)}$ that meets the required margin,
\begin{equation}
\widehat J_C(\pi_{\theta_k^{(e)}})-\widehat J_C(\pi_B)
\geq\rho_S\widehat H_{C,k},\qquad \rho_S\in(0,1].
\label{eq:md_student_gate}
\end{equation}
The accepted student becomes the next parent. If none qualifies, we keep the current parent. We carry the memory forward and draw a fresh batch for the next iteration (Algorithm~\ref{alg:md_complete}).

\section{Experiments}
\label{sec:experiments}

We evaluate MemDist on four interactive benchmarks with three Qwen3.5 backbones. We first compare task success and training cost across methods (Section~\ref{sec:exp_main}). We then study how memory helps the teacher correct the parent's mistakes and how the student learns from those corrections (Section~\ref{sec:exp_ablation}). Section~\ref{sec:exp_analysis} examines when students surpass their teachers, how cost scales with model size, and why high scores on ScienceWorld can coincide with low success rates.

\subsection{Experimental Setup}
\label{sec:exp_setup}

\paragraph{Benchmarks and backbones.}
We evaluate agents on household tasks in ALFWorld~\citep{shridhar2021alfworld}, online shopping in WebShop~\citep{yao2022webshop}, science experiments in ScienceWorld~\citep{wang2022scienceworld}, and workflows across applications in AutomationBench~\citep{shepard2026automationbench}. We use the dense 9B and 27B models and the 35B-A3B mixture-of-experts (MoE) model with $\sim$35B total and 3B active parameters. Task success rate (SR) is the percentage of episodes in which the agent completes the entire task (Appendix~\ref{app:benchmarks}).

\paragraph{Baselines.}
We compare MemDist with the unmodified Base model and the three groups of methods in Figure~\ref{fig:para_overview} (Appendix~\ref{app:baselines}).
\begin{enumerate}
\item \emph{Training-free recursive self-improvement (RSI).} MemP~\citep{fang2025memp} retrieves procedures by similarity. MemRL~\citep{zhang2026memrl} also uses the estimated utility of past experiences. Both build memory on training tasks, keep the weights fixed, and freeze the memory for evaluation.
\item \emph{Agentic post-training.} RFT~\citep{yuan2023rft} and iterative $\text{ReST}^{\text{EM}}$~\citep{singh2023restem} fine-tune on successful unaided rollouts, while GRPO~\citep{shao2024deepseekmath} uses group-relative advantages to update the policy online.
\item \emph{Recursive agentic post-training (RAPT).} PMD~\citep{liu2026pmd} updates procedural memory and distills a memory-assisted teacher online. SEED~\citep{wu2026seed} combines online RL with token-level on-policy distillation from a teacher guided by skills extracted in hindsight.
\end{enumerate}

All methods start from the same checkpoint for each backbone and use that model for rollouts. PMD and SEED use their current policy for reflection and hindsight analysis. Like MemDist, all baselines that update weights run without external memory at test time.

\paragraph{Training and evaluation.}
We select models on a validation set (Valid, denoted by $C$) and reserve the test set (Test) for final evaluation (Appendix~\ref{app:eval_protocol}). MemDist uses MemRL with the current parent's weights for discovery. The standalone MemRL baseline keeps the original weights. We report Valid and Test SR as mean $\pm$ std over three evaluations and count GPU-hours to the selected checkpoint or memory snapshot (Appendices~\ref{app:cost_model} and~\ref{app:training_configurations}).

\begin{table}[!tbp]
\centering
\caption{Task success rate (mean $\pm$ std across three evaluation runs, \%) and training compute (GPU-hours to the selected  
checkpoint or memory snapshot) across four benchmarks and three Qwen3.5 backbones. \textbf{Bold} and \underline{underlined} SR values rank first and second within each backbone. Bold costs identify MemDist as the reference. Average reports mean SR and total GPU-hours across benchmarks (multiples of MemDist in parentheses). \emph{Mem.} denotes external memory use at inference.}
\label{tab:exp_main}
\definecolor{mdTableBand}{HTML}{F4F6F8}
\definecolor{mdTableTint}{HTML}{FCF2EC}
\definecolor{mdTableAccent}{HTML}{B8431B}
\definecolor{mdTableInk}{HTML}{243044}
\def\Stack#1{\raisebox{\dimexpr.5\fontcharht\font`0-.5\height+.5\depth\relax}{\vbox{\kern1.5pt\hbox{#1}\kern1.5pt}}}
\def\SR#1#2{\Stack{\shortstack[c]{#1\\[-.15ex]{\fontsize{7}{8}\selectfont\color{mdTableInk}$\pm$#2}}}}
\def\Tot#1#2{\Stack{\shortstack[c]{#1\\[-.3ex]{\fontsize{7}{8}\selectfont(#2$\times$)}}}}
\def\NA{\textemdash}
\fontsize{9.3}{11}\selectfont
\setlength{\tabcolsep}{1.15pt}
\renewcommand{\arraystretch}{1.15}
\resizebox{\linewidth}{!}{%
\begin{tabular}{@{}l ccc@{\hspace{4pt}}ccc@{\hspace{4pt}}ccc@{\hspace{4pt}}ccc@{\hspace{4pt}}ccc c@{}}
\toprule
& \multicolumn{3}{c}{\textbf{ALFWorld}} & \multicolumn{3}{c}{\textbf{WebShop}} & \multicolumn{3}{c}{\textbf{ScienceWorld}} & \multicolumn{3}{c}{\textbf{AutomationBench}} & \multicolumn{3}{c}{\textbf{Average}} & \\
\cmidrule(lr){2-4}\cmidrule(lr){5-7}\cmidrule(lr){8-10}\cmidrule(lr){11-13}\cmidrule(lr){14-16}
\textbf{Method} & Valid & Test & Cost & Valid & Test & Cost & Valid & Test & Cost & Valid & Test & Cost & Valid & Test & Total Cost & \textbf{Mem.}\\
\midrule
\rowcolor{mdTableBand}\multicolumn{17}{@{}l}{\textbf{Qwen3.5-9B}}\\
Base & \SR{38.57}{1.24} & \SR{37.81}{1.88} & 0 & \SR{5.73}{1.97} & \SR{25.38}{0.53} & 0 & \SR{0.26}{0.45} & \SR{0.33}{0.29} & 0 & \SR{3.00}{0.00} & \SR{5.33}{0.58} & 0 & 11.89 & 17.21 & 0 & \ding{55}\\
MemP & \SR{58.33}{3.60} & \SR{52.49}{3.11} & 8.8 & \SR{17.45}{1.19} & \SR{29.05}{1.40} & 11.1 & \SR{10.42}{2.96} & \SR{11.33}{2.47} & 18.6 & \SR{6.33}{2.08} & \SR{6.67}{1.15} & 89.5 & 23.13 & 24.88 & \Tot{128.0}{0.3} & \ding{51}\\
MemRL & \SR{67.14}{3.11} & \SR{58.71}{2.62} & 8.9 & \SR{27.34}{2.82} & \SR{28.75}{1.06} & 13.2 & \SR{14.58}{1.19} & \SR{11.17}{0.29} & 14.3 & \SR{\underline{6.67}}{5.13} & \SR{9.33}{2.52} & 97.9 & 28.93 & 26.99 & \Tot{134.3}{0.3} & \ding{51}\\
\cmidrule(lr){1-17}
RFT & \SR{40.00}{1.43} & \SR{39.55}{1.49} & 47.6 & \SR{7.55}{0.45} & \SR{26.30}{1.91} & 29.8 & \SR{5.73}{0.90} & \SR{6.67}{0.29} & 24.1 & \SR{4.00}{0.00} & \SR{8.00}{1.00} & 37.9 & 14.32 & 20.13 & \Tot{139.3}{0.3} & \ding{55}\\
$\mathrm{ReST}^{\mathrm{EM}}$ & \SR{49.05}{2.06} & \SR{47.51}{3.76} & 252.0 & \SR{12.50}{1.35} & \SR{24.16}{1.40} & 165.3 & \SR{35.42}{0.45} & \SR{\underline{39.00}}{1.50} & 108.3 & \SR{5.67}{3.06} & \SR{\underline{10.67}}{0.58} & 133.8 & 25.66 & 30.33 & \Tot{659.4}{1.6} & \ding{55}\\
PMD & \SR{62.38}{1.09} & \SR{63.68}{1.55} & 27.9 & \SR{42.97}{1.56} & \SR{50.15}{3.47} & 8.2 & \SR{7.03}{0.78} & \SR{5.83}{0.29} & 13.7 & \SR{1.67}{1.15} & \SR{2.33}{2.31} & 115.9 & 28.51 & 30.50 & \Tot{165.7}{0.4} & \ding{55}\\
\addlinespace[1.5pt]
GRPO & \SR{\underline{82.14}}{1.24} & \SR{78.61}{1.14} & 124.7 & \SR{\textbf{78.39}}{0.90} & \SR{\underline{58.10}}{2.12} & 107.9 & \SR{\underline{39.06}}{0.78} & \SR{35.17}{0.29} & 175.8 & \SR{5.00}{1.00} & \SR{8.67}{0.58} & 414.5 & \underline{51.15} & \underline{45.14} & \Tot{822.9}{2.0} & \ding{55}\\
SEED & \SR{81.90}{2.18} & \SR{\underline{82.34}}{0.86} & 142.1 & \SR{63.80}{3.93} & \SR{52.60}{2.31} & 113.3 & \SR{33.59}{0.00} & \SR{28.00}{0.00} & 212.1 & \SR{6.33}{2.89} & \SR{8.33}{2.31} & 577.1 & 46.41 & 42.82 & \Tot{1,044.6}{2.6} & \ding{55}\\
\addlinespace[1.5pt]
\rowcolor{mdTableTint}\textbf{MemDist} & \SR{\textbf{90.48}}{0.41} & \SR{\textbf{87.06}}{3.37} & \textbf{59.3} & \SR{\underline{65.10}}{1.63} & \SR{\textbf{67.58}}{1.40} & \textbf{151.7} & \SR{\textbf{52.86}}{2.26} & \SR{\textbf{45.83}}{1.26} & \textbf{62.8} & \SR{\textbf{8.33}}{1.15} & \SR{\textbf{11.67}}{1.15} & \textbf{135.1} & \textbf{54.19} & \textbf{53.04} & \textcolor{mdTableAccent}{\Tot{\textbf{408.8}}{1.0}} & \ding{55}\\
\midrule
\rowcolor{mdTableBand}\multicolumn{17}{@{}l}{\textbf{Qwen3.5-35B-A3B (MoE)}}\\
Base & \SR{50.48}{5.07} & \SR{51.74}{3.76} & 0 & \SR{15.89}{0.90} & \SR{24.77}{1.59} & 0 & \SR{3.91}{0.78} & \SR{3.50}{1.00} & 0 & \SR{3.00}{1.00} & \SR{5.67}{1.15} & 0 & 18.32 & 21.42 & 0 & \ding{55}\\
MemP & \SR{80.48}{2.70} & \SR{72.64}{1.88} & 13.3 & \SR{47.14}{0.90} & \SR{44.95}{2.75} & 8.9 & \SR{31.25}{0.78} & \SR{21.00}{0.50} & 24.1 & \SR{\underline{7.33}}{1.53} & \SR{8.33}{0.58} & 21.9 & 41.55 & 36.73 & \Tot{68.1}{0.2} & \ding{51}\\
MemRL & \SR{85.24}{2.70} & \SR{76.62}{0.86} & 17.1 & \SR{46.35}{2.51} & \SR{49.85}{1.91} & 10.9 & \SR{29.17}{1.19} & \SR{20.83}{1.61} & 20.7 & \SR{\textbf{8.00}}{2.65} & \SR{\underline{13.00}}{2.65} & 42.4 & 42.19 & 40.07 & \Tot{91.2}{0.3} & \ding{51}\\
\cmidrule(lr){1-17}
RFT & \SR{55.48}{2.30} & \SR{55.72}{3.11} & 93.9 & \SR{25.00}{2.07} & \SR{42.51}{2.12} & 63.8 & \SR{6.77}{2.39} & \SR{8.17}{1.04} & 26.3 & \SR{5.00}{1.00} & \SR{7.00}{2.00} & 35.6 & 23.06 & 28.35 & \Tot{219.7}{0.7} & \ding{55}\\
$\mathrm{ReST}^{\mathrm{EM}}$ & \SR{64.52}{4.54} & \SR{65.17}{0.43} & 492.5 & \SR{38.80}{0.45} & \SR{45.57}{3.22} & 361.3 & \SR{\underline{52.86}}{1.97} & \SR{\underline{49.83}}{1.04} & 212.3 & \SR{6.00}{0.00} & \SR{\underline{13.00}}{2.65} & 125.1 & 40.55 & 43.39 & \Tot{1,191.2}{4.1} & \ding{55}\\
PMD & \SR{90.71}{0.71} & \SR{85.32}{1.55} & 74.5 & \SR{49.22}{0.78} & \SR{54.13}{2.43} & 26.1 & \SR{35.16}{1.35} & \SR{23.33}{0.76} & 17.2 & \SR{1.00}{0.00} & \SR{2.33}{1.15} & 187.5 & 44.02 & 41.28 & \Tot{305.4}{1.0} & \ding{55}\\
\addlinespace[1.5pt]
GRPO & \SR{91.43}{1.24} & \SR{86.57}{0.75} & 237.9 & \SR{66.67}{3.85} & \SR{\textbf{62.69}}{2.31} & 323.4 & \SR{44.01}{0.45} & \SR{37.67}{1.04} & 270.1 & \SR{3.67}{2.08} & \SR{7.33}{0.58} & 49.7 & \underline{51.44} & \underline{48.56} & \Tot{881.0}{3.0} & \ding{55}\\
SEED & \SR{\underline{92.38}}{1.09} & \SR{\underline{89.80}}{1.88} & 291.7 & \SR{\underline{76.56}}{2.07} & \SR{57.80}{0.92} & 235.1 & \SR{27.86}{0.90} & \SR{20.67}{0.29} & 461.1 & \SR{6.33}{2.08} & \SR{10.00}{1.73} & 241.5 & 50.79 & 44.57 & \Tot{1,229.3}{4.2} & \ding{55}\\
\addlinespace[1.5pt]
\rowcolor{mdTableTint}\textbf{MemDist} & \SR{\textbf{95.71}}{1.43} & \SR{\textbf{92.29}}{2.15} & \textbf{126.6} & \SR{\textbf{77.08}}{2.26} & \SR{\underline{60.24}}{1.91} & \textbf{62.8} & \SR{\textbf{74.48}}{1.63} & \SR{\textbf{61.00}}{1.73} & \textbf{63.5} & \SR{\textbf{8.00}}{2.00} & \SR{\textbf{14.67}}{1.53} & \textbf{41.2} & \textbf{63.82} & \textbf{57.05} & \textcolor{mdTableAccent}{\Tot{\textbf{294.1}}{1.0}} & \ding{55}\\
\midrule
\rowcolor{mdTableBand}\multicolumn{17}{@{}l}{\textbf{Qwen3.5-27B}}\\
Base & \SR{56.19}{2.18} & \SR{53.23}{1.14} & 0 & \SR{17.97}{3.12} & \SR{28.44}{1.59} & 0 & \SR{0.26}{0.45} & \SR{0.33}{0.29} & 0 & \SR{10.33}{1.15} & \SR{16.67}{0.58} & 0 & 21.19 & 24.67 & 0 & \ding{55}\\
MemP & \SR{81.67}{2.18} & \SR{77.61}{0.75} & 21.6 & \SR{36.98}{1.19} & \SR{34.56}{2.12} & 13.9 & \SR{15.36}{0.45} & \SR{12.50}{0.87} & 83.7 & \SR{14.67}{2.89} & \SR{21.00}{2.65} & 100.4 & 37.17 & 36.42 & \Tot{219.5}{0.3} & \ding{51}\\
MemRL & \SR{87.14}{1.89} & \SR{80.10}{2.40} & 34.4 & \SR{40.10}{0.90} & \SR{40.67}{2.31} & 27.2 & \SR{29.43}{0.45} & \SR{22.33}{0.29} & 94.3 & \SR{15.67}{0.58} & \SR{\underline{24.00}}{2.65} & 95.6 & 43.09 & 41.78 & \Tot{251.5}{0.3} & \ding{51}\\
\cmidrule(lr){1-17}
RFT & \SR{62.86}{1.24} & \SR{56.72}{0.75} & 151.2 & \SR{20.83}{1.63} & \SR{30.28}{0.92} & 75.1 & \SR{8.07}{0.90} & \SR{7.50}{0.50} & 56.9 & \SR{8.33}{2.52} & \SR{17.00}{3.00} & 88.7 & 25.02 & 27.87 & \Tot{371.9}{0.5} & \ding{55}\\
$\mathrm{ReST}^{\mathrm{EM}}$ & \SR{71.19}{1.80} & \SR{66.92}{3.83} & 835.2 & \SR{31.51}{1.80} & \SR{29.97}{4.34} & 437.5 & \SR{58.85}{0.90} & \SR{51.33}{1.53} & 394.8 & \SR{9.33}{2.52} & \SR{15.67}{2.08} & 181.0 & 42.72 & 40.97 & \Tot{1,848.6}{2.3} & \ding{55}\\
PMD & \SR{88.33}{0.41} & \SR{87.31}{0.75} & 80.0 & \SR{50.00}{0.78} & \SR{51.99}{1.06} & 30.2 & \SR{59.64}{0.45} & \SR{47.33}{0.29} & 192.4 & \SR{9.00}{1.00} & \SR{12.67}{3.51} & 120.5 & 51.74 & 49.83 & \Tot{423.0}{0.5} & \ding{55}\\
\addlinespace[1.5pt]
GRPO & \SR{92.62}{0.41} & \SR{\textbf{91.79}}{1.49} & 1,216.5 & \SR{75.52}{1.97} & \SR{\underline{58.10}}{2.80} & 630.7 & \SR{37.50}{1.56} & \SR{35.33}{0.76} & 650.8 & \SR{\underline{18.67}}{1.53} & \SR{23.00}{1.00} & 549.0 & 56.08 & 52.06 & \Tot{3,047.0}{3.8} & \ding{55}\\
SEED & \SR{\underline{93.10}}{1.09} & \SR{86.07}{1.14} & 1,263.1 & \SR{\textbf{80.47}}{1.35} & \SR{50.46}{1.59} & 600.0 & \SR{\underline{71.09}}{0.78} & \SR{\underline{58.67}}{0.58} & 524.0 & \SR{11.33}{2.08} & \SR{16.67}{2.52} & 97.1 & \underline{64.00} & \underline{52.97} & \Tot{2,484.2}{3.1} & \ding{55}\\
\addlinespace[1.5pt]
\rowcolor{mdTableTint}\textbf{MemDist} & \SR{\textbf{97.38}}{0.41} & \SR{\underline{90.80}}{0.86} & \textbf{295.4} & \SR{\underline{78.39}}{0.45} & \SR{\textbf{64.53}}{3.22} & \textbf{156.0} & \SR{\textbf{77.86}}{1.63} & \SR{\textbf{68.67}}{1.76} & \textbf{158.8} & \SR{\textbf{21.00}}{2.65} & \SR{\textbf{27.33}}{2.08} & \textbf{183.5} & \textbf{68.66} & \textbf{62.83} & \textcolor{mdTableAccent}{\Tot{\textbf{793.6}}{1.0}} & \ding{55}\\
\bottomrule
\end{tabular}%
}
\end{table}

\subsection{Main Results}
\label{sec:exp_main}

\paragraph{Overall performance.}
MemDist achieves the highest Test SR in 10 of 12 settings. Averaged over the four benchmarks, it outperforms the strongest baseline on each backbone by \textbf{7.9--9.9 percentage points} (Table~\ref{tab:exp_main}). GRPO leads by about one point on ALFWorld-27B and 2.45 points on WebShop-35B-A3B. In both settings, GRPO uses over four times the compute of MemDist.\par MemP and MemRL keep their weights fixed and use only $0.2$--$0.3\times$ the total compute of MemDist. Even the stronger of the two, MemRL, trails MemDist by 17.0--26.0 points in average Test SR. MemDist also outperforms RFT and $\text{ReST}^{\text{EM}}$ in all 12 settings.

\paragraph{Long-horizon workflows on AutomationBench.}
AutomationBench requires agents to coordinate API calls across applications for up to 50 turns. Base completes only 5.33\%--16.67\% of test tasks. GRPO and SEED improve on Base by at most 6.33 points. During discovery, MemDist reuses procedures learned on earlier tasks to guide subsequent API calls. It then distills the trajectories that improve on the parent's unaided attempts. Across the three backbones, MemDist gains \textbf{6.3--10.7 points} over Base and achieves the highest Test SR on each.

\begin{figure}[H]
\centering
\includegraphics[width=\linewidth]{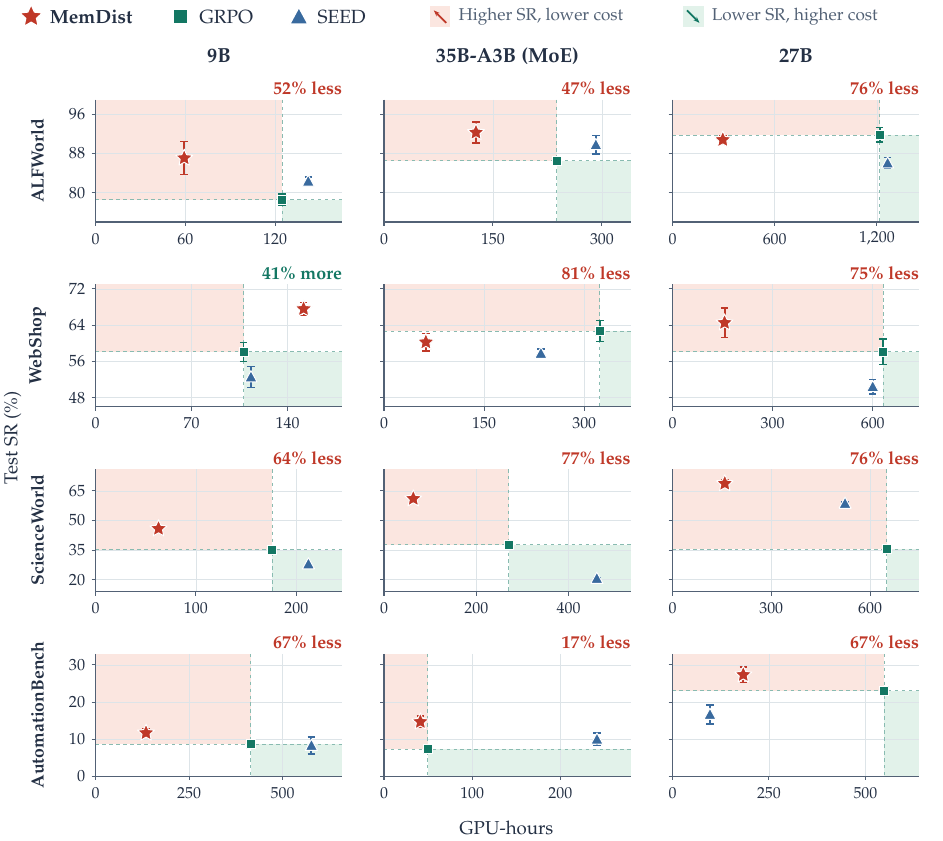}
\caption{\textbf{Test SR versus training cost.} Markers show mean Test SR and vertical lines span $\pm$ one std. Percentages give the change in MemDist's GPU-hours relative to GRPO. Shading marks higher SR at lower cost (upper left) or the reverse (lower right).}
\label{fig:exp_cost_quality}
\end{figure}

\paragraph{Compute efficiency.}
Across 24 comparisons with GRPO and SEED, MemDist achieves higher Test SR in 22, uses fewer GPU-hours in 21, and does both in 19 (Figure~\ref{fig:exp_cost_quality}). MemDist costs more than both baselines on WebShop-9B and more than SEED on AutomationBench-27B. In the latter case, SEED selects its first checkpoint at step 5 and matches Base on Test. Across all four benchmarks, MemDist uses \textbf{50--74\%} fewer GPU-hours than GRPO, \textbf{61--76\%} fewer than SEED, and 38--75\% fewer than $\text{ReST}^{\text{EM}}$.

\subsection{Ablation Studies}
\label{sec:exp_ablation}

On ALFWorld-9B, we vary how the teacher builds memory and how the student learns from it (Table~\ref{tab:exp_components}). We then study which trajectories to keep under a fixed token budget and how this choice affects performance over multiple iterations (Table~\ref{tab:exp_data}).

\paragraph{Teacher corrections.}
On the 512 training tasks in Table~\ref{tab:exp_data}(b), the parent solves 218 unaided. With memory, the teacher solves 408 on its first attempt, a net gain of 190. It corrects \textbf{198 of the 294} parent failures but misses 8 tasks the parent solved. With up to ten attempts it corrects 238 failures. The first attempt accounts for 83.2\% of these corrections (Figure~\ref{fig:md_coverage}).

\begin{table}[H]
\centering
\caption{Ablation of memory discovery routine and policy update objective on ALFWorld-9B. SR is reported as mean $\pm$ std (\%); $\Delta$ denotes Test SR relative to our default \textbf{MemRL + SFT} setting. Costs are in GPU-hours. Each row reports the student checkpoint selected in its own run. Panel (b) costs exclude discovery, initial trajectory selection, and evaluation. For SFT, loop cost is the training time on prepared trajectories. $^\dagger$The OPD loop also includes online student rollouts and teacher scoring.}
\label{tab:exp_components}
\small
\setlength{\tabcolsep}{4.2pt}
\newcommand{\hl}{\cellcolor{mdHighlight}}
\begin{tabular}{@{}ll ccc rr@{}}
\toprule
\textbf{Update} & \textbf{Discovery} & \textbf{Valid SR (\%)} & \textbf{Test SR (\%)} & \textbf{$\Delta$ Test} & \textbf{Update (h)} & \textbf{Total (h)} \\
\midrule
\multicolumn{7}{@{}l}{\textit{(a) Full multi-iteration training through selected checkpoint}} \\
\multirow{3}{*}{\shortstack[l]{\textbf{SFT}\\{\scriptsize(off-policy)}}}
 & \hl\textbf{MemRL} {\scriptsize(utility)} & \hl\textbf{90.48 $\pm$ 0.41} & \hl\textbf{87.06 $\pm$ 3.37} & \hl Ref. & \hl 6.49 & \hl\textbf{59.27} {\scriptsize(1.0$\times$)} \\
 & MemP {\scriptsize(similarity)} & 79.05 $\pm$ 2.97 & 76.62 $\pm$ 1.72 & $-$10.44 & 2.83 & 27.17 {\scriptsize(0.5$\times$)} \\
 & None {\scriptsize(pass@10)} & 45.00 $\pm$ 2.86 & 41.79 $\pm$ 1.29 & $-$45.27 & 45.56 & 100.08 {\scriptsize(1.7$\times$)} \\
\cmidrule(lr){1-7}
\multirow{2}{*}{\shortstack[l]{OPD\\{\scriptsize(on-policy)}}}
 & MemRL {\scriptsize(utility)} & 83.57 $\pm$ 2.58 & 83.08 $\pm$ 1.14 & $-$3.98 & 20.50 & 167.20 {\scriptsize(2.8$\times$)} \\
 & MemP {\scriptsize(similarity)} & 82.38 $\pm$ 0.41 & 75.62 $\pm$ 1.88 & $-$11.44 & 13.48 & 118.11 {\scriptsize(2.0$\times$)} \\
\midrule
\multicolumn{5}{@{}l}{\textit{(b) Single iteration with a fixed teacher per discovery routine}} & \textbf{Update (h)} & \textbf{Update loop (h)} \\
\multirow{3}{*}{\shortstack[l]{\textbf{SFT}\\{\scriptsize(off-policy)}}}
 & \hl\textbf{MemRL} {\scriptsize(utility)} & \hl\textbf{79.52 $\pm$ 4.19} & \hl\textbf{78.11 $\pm$ 2.40} & \hl Ref. & \hl\textbf{3.21} & \hl\textbf{3.21} \\
 & MemP {\scriptsize(similarity)} & 75.48 $\pm$ 3.38 & 73.88 $\pm$ 3.95 & $-$4.23 & 2.99 & 2.99 \\
 & None {\scriptsize(pass@10)} & 40.00 $\pm$ 3.27 & 38.31 $\pm$ 2.28 & $-$39.80 & 5.59 & 5.59 \\
\cmidrule(lr){1-7}
\multirow{2}{*}{\shortstack[l]{OPD\\{\scriptsize(on-policy)}}}
 & MemRL {\scriptsize(utility)} & 69.05 $\pm$ 1.80 & 67.16 $\pm$ 1.29 & $-$10.95 & 6.83 & 24.18$^\dagger$ \\
 & MemP {\scriptsize(similarity)} & 64.52 $\pm$ 1.80 & 60.45 $\pm$ 1.49 & $-$17.66 & 6.76 & 21.10$^\dagger$ \\
\bottomrule
\end{tabular}
\end{table}

\paragraph{Discovery and distillation methods.}
After one SFT iteration, Test SR rises from 38.31\% with ten unaided attempts per task to 73.88\% with MemP and 78.11\% with MemRL (Table~\ref{tab:exp_components}(b)). The same ordering holds over multiple iterations (41.79\%, 76.62\% and 87.06\%).\par On-policy distillation (OPD) repeatedly samples student rollouts for the teacher to score. SFT reuses the selected trajectories. For each fixed teacher, SFT leads OPD by 11--13 Test SR points while using less than one seventh of the GPU-hours for the update loop. Over full training with MemRL, SFT leads by 3.98 points and uses 65\% fewer GPU-hours.

\paragraph{Trajectory selection.}
With a fixed token budget, keeping a solution the parent already knows can displace a correction. In Table~\ref{tab:exp_data}(b), each student trains on 3.29M tokens from the same teacher. Sampling from all attempts yields 66.92\% Test SR. \emph{First success} draws from the 456 tasks the teacher solves and reaches 75.87\%. Of the 284 solutions used for training, 150 correct parent failures. By excluding tasks the parent solved, \emph{First improvement} fits all 238 corrections into the same budget. Their share of supervised tokens rises from 62.7\% to 100\% (Appendix~\ref{app:md_slots}), and Test SR reaches \textbf{76.87\%} (309 vs.\ 305 successes in 402 attempts).

Over multiple iterations, each accepted student also changes the next teacher. \emph{First improvement} scores 87.06\%, 5.47 points above \emph{First success} with 38\% fewer tokens (Table~\ref{tab:exp_data}(a)). Keeping the first attempt uses $2.2\times$ as many tokens and scores 5.22 points lower.

\begingroup
\setlength{\intextsep}{4pt}
\renewcommand{\arraystretch}{.95}
\begin{table}[H]
\centering
\caption{Trajectory selection on ALFWorld-9B. SR is the mean $\pm$ std (\%) over three evaluations. $\Delta$ gives the difference in Test SR from \textbf{First improvement} in percentage points. In (b), all three students train on 3.29M supervised tokens from the same frozen MemRL teacher.}
\label{tab:exp_data}
\small
\setlength{\tabcolsep}{3.8pt}
\begin{tabular}{@{}l c r r cc r@{}}
\toprule
\textbf{Selection Rule} & \textbf{Criterion} & \textbf{Traj.} & \textbf{Tokens (M)} & \textbf{Valid SR (\%)} & \textbf{Test SR (\%)} & \textbf{$\Delta$ Test} \\
\midrule
\multicolumn{7}{@{}l}{\textit{(a) Full training through the selected checkpoint}} \\
First attempt, any outcome & Any $G$ & 1,024 & 7.32 {\scriptsize(2.2$\times$)} & 86.90 $\pm$ 1.09 & 81.84 $\pm$ 2.28 & $-$5.22 \\
First success & $G{=}1$ (1st/task) & 958 & 5.29 {\scriptsize(1.6$\times$)} & 86.90 $\pm$ 3.22 & 81.59 $\pm$ 0.86 & $-$5.47 \\
\rowcolor{mdHighlight}\textbf{First improvement (Ours)} & \textbf{$G{>}b_i$ (1st)} & \textbf{457} & \textbf{3.30} {\scriptsize(1.0$\times$)} & \textbf{90.48 $\pm$ 0.41} & \textbf{87.06 $\pm$ 3.37} & \textbf{Ref.} \\
\midrule
\multicolumn{7}{@{}l}{\textit{(b) Single iteration with a fixed teacher and equal supervision budget}} \\
All attempts, any outcome & Any $G$ & 202 & 3.29 & 70.00 $\pm$ 1.24 & 66.92 $\pm$ 2.15 & $-$9.95 \\
First success & $G{=}1$ (1st/task) & 284 & 3.29 & 78.10 $\pm$ 2.06 & 75.87 $\pm$ 2.15 & $-$1.00 \\
\rowcolor{mdHighlight}\textbf{First improvement (Ours)} & \textbf{$G{>}b_i$ (1st)} & \textbf{238} & \textbf{3.29} & \textbf{79.05 $\pm$ 2.70} & \textbf{76.87 $\pm$ 2.24} & \textbf{Ref.} \\
\bottomrule
\end{tabular}
\end{table}

\subsection{Discussion}
\label{sec:exp_analysis}

\paragraph{Student gains over the teacher.}
Across 38 accepted updates in Figure~\ref{fig:exp_teacher_student}, teachers gain 8.7 Valid SR points over the parent on average and students gain 14.3. Students surpass their teachers in \textbf{30 of 38 updates (79\%)} and lead by 5.6 points on average. To qualify, a student only has to improve on the parent by the required margin.

\begin{figure}[!htbp]
\centering
\includegraphics[trim=0 7bp 0 7bp,clip,width=.93\linewidth]{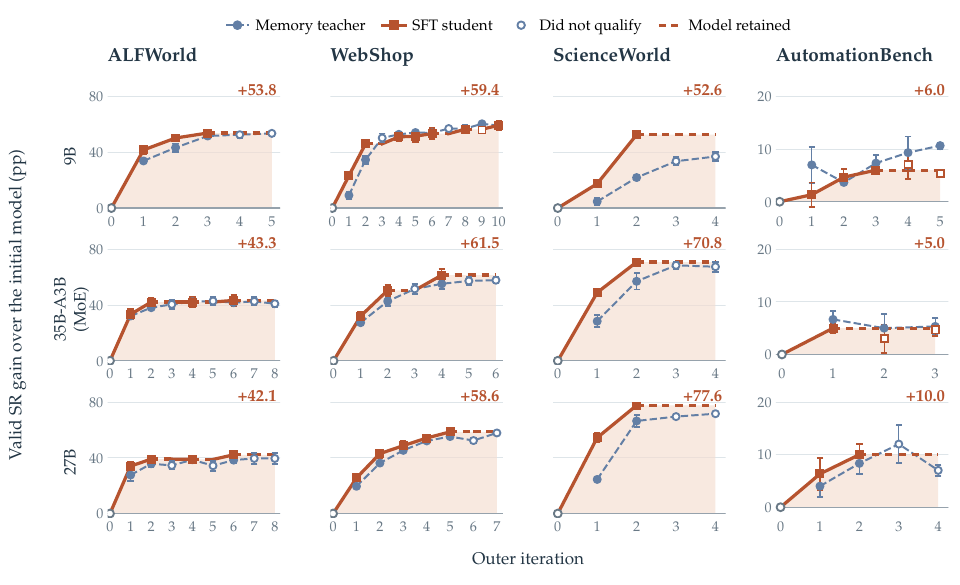}
\caption{Cumulative Valid SR gains from each run's initial parent evaluation. Blue circles show memory teachers and orange squares show SFT students. Open markers show candidates that failed validation. Dashed orange segments carry forward the last accepted student. Error bars show the std of paired gains, and labels give the final retained gain. AutomationBench uses a narrower vertical scale.}
\label{fig:exp_teacher_student}
\end{figure}

\emph{Single-action interventions.} To estimate the gain in Equation~\eqref{eq:md_binary_action}, we vary one action on 32 ALFWorld-9B training tasks and let the teacher finish. We call steps where successful and failed attempts diverge \emph{branch points}. Weighting the teacher's actions by success probability raises estimated SR by 4.29 points at branch points and 0.13 at random steps. At branch points, replacing the parent's action with the student's raises SR by 6.95 points.

\emph{Unaided task completion.} On all 140 validation tasks, the same student achieves 79.05\% SR without memory, compared with 65.00\% for the teacher (Figure~\ref{fig:md_transfer_stages}, Appendix~\ref{app:md_transfer_study}). \citet{ibrahim2025rag} found that both 7B and 14B students outperformed their retrieval-augmented teachers on ALFWorld.\par We also track ALFWorld training tasks the parent failed but the teacher solved. We follow only those whose solutions entered SFT. If the task reappears before the next update, the student succeeds unaided on its first try in 28 of 40 cases at 27B and 27 of 45 at 35B-A3B. Across all four benchmarks, we also examine held-out validation tasks in accepted updates where the parent failed all three attempts and the teacher succeeded at least once. The student solves these tasks unaided in \textbf{63.2\%} of attempts (1,036/1,638, Appendix~\ref{app:teacher_student}).

\paragraph{Training cost by model size.}
From 9B to 27B, total GPU-hours grow more slowly for MemDist than for GRPO and SEED (Figure~\ref{fig:exp_cost_model}). On ALFWorld, costs rise by factors of $5.0$, $9.8$ and $8.9$, respectively. On WebShop, the factors are $1.03$, $5.85$ and $5.30$. MemDist's first WebShop iteration takes $2.03\times$ as long at 27B, but the selected student comes from iteration 5 at 27B and iteration 10 at 9B. We also measure how long each baseline takes to reach the first 9B student's Valid SR. Relative to one MemDist iteration, this time increases by a factor of $1.60$--$2.54$ from 9B to 27B on these two benchmarks (Table~\ref{tab:app_time_ratio}). MemDist and SEED scale similarly on ScienceWorld. On AutomationBench, SEED selects a much earlier checkpoint at 27B.

\begin{figure}[H]
\centering
\includegraphics[width=\linewidth]{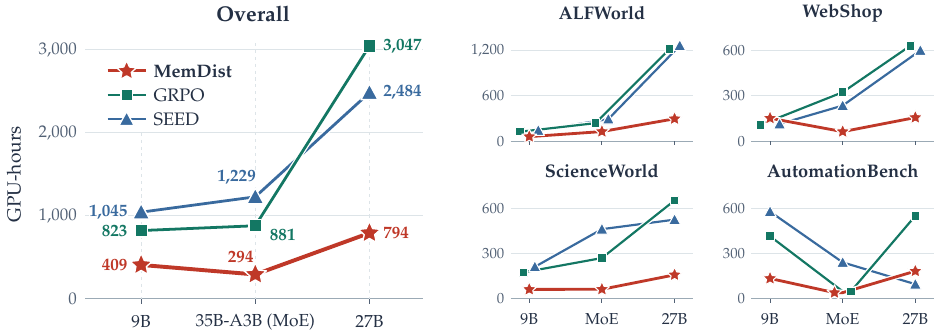}
\caption{\textbf{Training cost by backbone.} We report GPU-hours to the selected checkpoints in total (left) and for each benchmark (right). ALFWorld uses a wider vertical scale.}
\label{fig:exp_cost_model}
\end{figure}
\endgroup

To isolate the effect of model size, we hold the amount of work fixed for each method. Let $f_m$ be the fraction of method $m$'s cost spent on weight updates at 9B. As the model grows to $N$, suppose the unit cost of updates grows by a factor $\zeta_U$ and that of rollouts and other work by $\zeta_R$. The difference in cost growth is then (Appendix~\ref{app:cost_model})
\begin{equation}
\frac{\mathcal C_{\mathrm{RL}}(N)}{\mathcal C_{\mathrm{RL}}(9\mathrm{B})}-\frac{\mathcal C_{\mathrm{MD}}(N)}{\mathcal C_{\mathrm{MD}}(9\mathrm{B})}
=(f_{\mathrm{RL}}-f_{\mathrm{MD}})(\zeta_U-\zeta_R).
\label{eq:exp_cost_growth}
\end{equation}
If the cost per update grows faster than the cost per rollout ($\zeta_U>\zeta_R$), costs grow more slowly for the method that spends less of its budget on updates. Backpropagation and optimizer state offloading can contribute to this difference (Table~\ref{tab:app_cost_configs}). Online RL updates the policy after every batch of rollouts, whereas MemDist trains only on selected trajectories. At 9B, SFT accounts for \textbf{11.0\%} of its training cost on ALFWorld and \textbf{6.1\%} on WebShop.

\paragraph{Reflection and partial-credit stalling.}
ScienceWorld awards partial credit for intermediate steps. An incorrect final answer can reduce the score to $-100$, whereas an agent that times out after 20 steps keeps its partial credit. At 27B, GRPO earns a higher mean score than MemDist but completes far fewer tasks (35.33\% vs.\ 68.67\% Test SR, Appendix~\ref{app:score_sr}). On thermometer tasks, GRPO succeeds in 32 of 75 trials. All 43 failures time out with at least 75 points. The memory-free student completes 59 of 75 trials.\par An earlier training example illustrates how memory can help the agent finish an experiment (Figure~\ref{fig:app_case_study}). A reflection identifies two missing \texttt{focus} actions. With this hint the teacher completes the task, and the resulting trajectory enters SFT. On a separate conductivity test (\texttt{sciworld\_1994}), the 27B GRPO agent reaches 60 points and times out on every attempt. MemDist correctly classifies the plastic fork in all nine trials across the three backbones.

\FloatBarrier

\section{Conclusion}
\label{sec:conclusion}

We introduced \textbf{MemDist}, a framework for recursive agentic post-training (RAPT). The model first uses feedback from its own attempts to build a memory while its weights remain fixed. For each task, it keeps the first valid trajectory that meets the return threshold and improves on its unaided attempt. The student learns from these trajectories without access to memory and replaces the parent only if it improves on the validation set.\par Selection gives higher-return trajectories more weight in the training data (Proposition~\ref{prop:md_tilt}). The student can surpass the teacher even if some of this gain is lost during distillation (Theorem~\ref{thm:md_selection_transfer}).\par Across four benchmarks, MemDist achieves the highest average Test SR on all three Qwen3.5 backbones (9B, 27B and 35B-A3B). It uses 50--74\% fewer GPU-hours in total than GRPO and 61--76\% fewer than SEED. On ALFWorld and WebShop, MemDist saves a larger share of the training cost at 27B than at 9B.

\paragraph{Limitations.} MemDist needs verifiable feedback to compare trajectories and a held-out validation set to decide when to update the model. Both can be hard to obtain for open-ended tasks. Even when feedback is available, an agent can earn more partial credit without completing more tasks, as we observe on AutomationBench. One direction for future work is to use both task scores and completion rates when deciding whether to accept a student. Our experiments on ALFWorld suggest that deriving tighter bounds on imitation error could help explain when a memory-free student can outperform its teacher (Corollary~\ref{cor:md_binary}).

\newpage

\appendix
\sloppy\relpenalty=25\binoppenalty=50
\section{Analysis of Memory-Guided Self-Distillation}
\label{app:md_theory}

MemDist uses memory to find solutions to tasks the parent failed. We first study which solutions the teacher finds and which ones enter training. We then analyze how well the student learns these solutions without memory, how its decisions affect its return, and how accepted updates improve the parent over successive iterations.

\subsection{Discovery and Task Coverage}
\label{app:md_setting}

\paragraph{Paired parent and teacher attempts.}
Fix the parent and the teacher's memory snapshot in iteration $k$. On task $x\sim\nu$, the trajectory distributions $P_{\pi_B}$ and $P_{\pi_T}$ include the decoding rules used to sample actions. The public history $h_t$ records the task, actions and observations. When the teacher retrieves a hint at the start of an episode, $R_{k,r}$ in Equation~\eqref{eq:md_teacher} describes the conditional distribution of that same hint given $h_t$ at later turns.\par All three policies share the same environment. Marginalizing the latent states in Section~\ref{sec:md_setting} gives the initial observation distribution $\kappa_x(o_0)$ and the probability $\kappa_x(o_{t+1}\mid h_t,a_t)$ of the next observation. Given $h_t$, we assume independent retrieval and environment noise.

On a binary task, let $\mathcal B$ denote success on one unaided parent attempt and $\mathcal T$ success on one teacher attempt with memory. If both succeed or both fail, their scores cancel in the difference,
\begin{equation}
J_\nu(\pi_T)-J_\nu(\pi_B)=
\underbrace{\Pr(\mathcal B^c\cap\mathcal T)}_{\text{corrections}}-
\underbrace{\Pr(\mathcal B\cap\mathcal T^c)}_{\text{regressions}} .
\label{eq:app_paired}
\end{equation}
The first term counts opportunities for the student to learn from the teacher. On the 512 training tasks in Table~\ref{tab:exp_data}(b), the teacher corrects 198 parent failures on its first attempt and misses 8 tasks the parent solved. The net gain is $(198-8)/512=37.1$ percentage points. This comparison includes variation from sampling both policies.

\paragraph{Retrieval and correction probability.}
To isolate how retrieval affects the chance of a correction, fix the task, the parent's return and the teacher's weights. Let $p(S)$ be the probability of a valid improvement given a hint $S$. Changing the distribution of hints from $R_0$ to $R_1$ changes the probability of improvement by $\sum_S(R_1(S)-R_0(S))p(S)$. In particular, shifting probability mass $\delta$ from $S_0$ to $S_1$ adds $\delta[p(S_1)-p(S_0)]$. Retrieval helps when the teacher is more likely to correct the mistake with the new hint.

Retrieval can affect both how often the teacher corrects an error and which actions lead to the correction. Table~\ref{tab:exp_components} measures the combined effect on the student. Appendix~\ref{app:md_gradient} separates the two effects on the initial SFT gradient.

\paragraph{Trajectory eligibility.}
For each teacher attempt we record $\bar\tau=(\tau,\ell)$. The public trajectory $\tau$ determines the return. The flags $\ell$ indicate whether the teacher used memory and which decisions can be supervised. We require memory use and at least one such decision (Appendix~\ref{app:execution}). Let $\bar P_T$ denote the distribution of teacher records. Given $x$, we draw the parent return $b$ from $\rho_k(db\mid x)$ independently of the teacher's attempts. For $z=(x,b)$, write $\rho_k(dz)=\nu(dx)\rho_k(db\mid x)$. With the teacher fixed and the environment reset between independent attempts, each attempt meets the criteria in Equation~\eqref{eq:md_event} with probability $p_T(z)=\bar P_T(E_z\mid x)$.

For a fixed task and parent return, $\alpha_K(z)=1-(1-p_T(z))^K$ is the probability that we keep an example and $w_K(z)=\sum_{j=0}^{K-1}(1-p_T(z))^j$ is the expected number of attempts. We average over the parent's possible returns to find how often each task contributes to training,
\begin{equation}
a_K(x)=\mathbb E_{b\mid x}\alpha_K(x,b),\qquad
c_K=\mathbb E_\nu a_K(x),\qquad
\mu_{K,X}(dx)=\nu(dx)a_K(x)/c_K .
\label{eq:md_sampling_quantities}
\end{equation}
Here $a_K(x)$ is the probability that task $x$ supplies an example, and $c_K$ is the expected fraction of tasks that do so. For $c_K>0$, $\mu_{K,X}$ gives the distribution of tasks among the retained examples. We call $\mathcal X_K^+=\{x:a_K(x)>0\}$ the covered tasks and write $\mathcal X_K^0$ for the rest. Coverage means that a task can supply an example. It need not do so in every batch.

\newpage
\subsection{Selection of Advantage Trajectories}
\subsubsection{First improvement under a finite budget}
\label{app:md_sampling}

For a fixed parent score, additional attempts increase the chance of finding an improvement. Once we condition on finding one, its distribution no longer depends on the attempt budget.

\begin{mdlemma}[First-hit distribution, retention, and cost]\label{lem:md_first_hit}
Fix $z=(x,b)$, let $P_T=\bar P_T(\cdot\mid x)$ with hit probability $p=P_T(E_z)$, and let $\tau_1,\ldots,\tau_K\overset{\mathrm{iid}}\sim P_T$ independently of $b$. Let $j^\star=\min\{j\leq K:\tau_j\in E_z\}$ ($\infty$ if none) and $\tau^\star=\tau_{j^\star}$ when $j^\star\leq K$. For any trajectory set $A$, $\Pr(j^\star\leq K,\tau^\star\in A\mid z)=w_K(p)P_T(A\cap E_z)$. In particular, a trajectory is retained with probability
\[
\Pr(j^\star\leq K\mid z)=\alpha_K(p)=1-(1-p)^K,
\]
and if $p>0$, $\tau^\star$ conditioned on retention follows $P_T(\cdot\mid E_z)$. Stopping after the first hit requires $N_T=\min\{j^\star,K\}$ attempts, with expectation
\[
\mathbb E[N_T\mid z]=w_K(p)=\sum_{j=0}^{K-1}(1-p)^j
=\begin{cases}\alpha_K(p)/p,&p>0,\\ K,&p=0.\end{cases}
\]

\end{mdlemma}
\begin{proof}
For $1\leq j\leq K$, the event $\{j^\star=j,\tau^\star\in A\}$ requires the first $j-1$ attempts to miss $E_z$ and the next to fall in $A\cap E_z$. Its probability is $(1-p)^{j-1}P_T(A\cap E_z)$. Summing over $j$ yields $w_K(p)P_T(A\cap E_z)$. Setting $A$ to the full trajectory space gives $\Pr(j^\star\leq K\mid z)=pw_K(p)=\alpha_K(p)$, and dividing by $\alpha_K(p)$ when $p>0$ gives $P_T(A\mid E_z)$. Finally, $\Pr(N_T\geq j\mid z)=(1-p)^{j-1}$ for $1\leq j\leq K$. Summing these tail probabilities yields $\mathbb E[N_T\mid z]=w_K(p)$.
\end{proof}

For fixed $z$, suppose at least one attempt qualifies. The first qualifying attempt and a uniform draw from all qualifying attempts both follow $P_T(\cdot\mid E_z)$. In expectation, using the first gives the same gradient as averaging over all qualifying attempts for that task.

Raising the cap from $K$ to $K+1$ increases the probability of a valid improvement by $p(1-p)^K$ at an expected cost of $(1-p)^K$ additional attempts. For any fixed $K>1$, a higher $p$ increases coverage and reduces the expected number of attempts.

\begin{figure}[H]
\centering
\includegraphics[width=.96\linewidth]{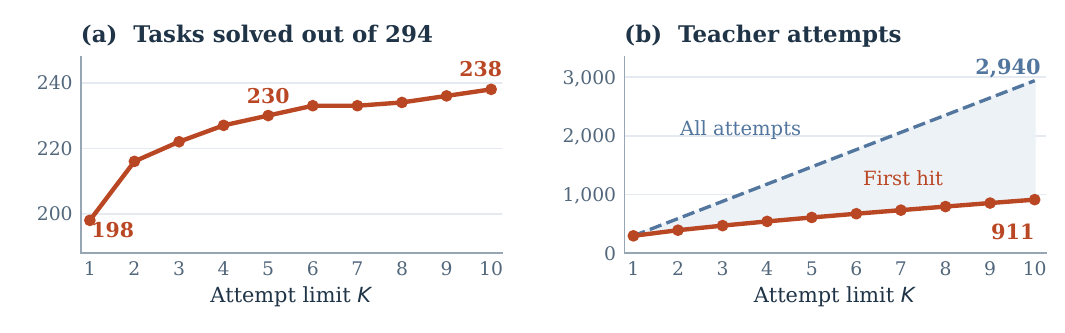}
\caption{Coverage and sampling cost on ALFWorld-9B. For the 294 tasks the parent missed in Table~\ref{tab:exp_data}(b), we replay the teacher's ten attempts in order. (a) Tasks corrected within $K$ attempts. (b) Attempts used when sampling stops at the first correction or at $K$, compared with taking all $K$ attempts.}
\label{fig:md_coverage}
\end{figure}

\paragraph{Coverage and sampling cost.}
Raising $K$ from 5 to 10 corrects eight more tasks (230 to 238) and costs 304 more attempts (607 to 911). At $K=10$, stopping at the first correction would keep the same examples using only 911 of 2,940 attempts. These counts exclude discovery, parent attempts and tasks the parent solved.

\newpage
\subsubsection{Task selection and trajectory weights}
\label{app:md_tilt}
\label{app:md_slots}

\paragraph{Task distribution.}
The parent score affects which tasks yield examples. By Lemma~\ref{lem:md_first_hit}, the joint distribution of the reference $z$ and the retained record, and its marginal over $z$, are
\begin{equation}
\bar q_K(dz,d\bar\tau)=\frac{\rho_k(dz)}{c_K}\,w_K(z)\bar P_T(d\bar\tau\mid x)\mathbf1_{E_z}(\bar\tau),
\qquad
\mu_K(dz)=\rho_k(dz)\alpha_K(z)/c_K.
\label{eq:app_joint_selected}
\end{equation}
On binary tasks with $g_0=1$, let $r_K(x)=1-(1-p_T^v(x))^K$ be the probability that the teacher finds a valid solution. In Table~\ref{tab:exp_data}(b), \emph{First success} (S) keeps the first valid solution, while \emph{First improvement} (I) keeps it only if the parent failed. Since the parent and teacher sample independently, the retention probabilities are $r_K(x)$ and $(1-p_B(x))r_K(x)$. Before we match token budgets, the two rules thus sample training tasks from
\begin{equation}
\mu_{\mathrm{S}}(dx)=\frac{\nu(dx)r_K(x)}{\mathbb E_\nu r_K(x)},\qquad
\mu_{\mathrm{I}}(dx)=
\mu_{\mathrm{S}}(dx)\frac{1-p_B(x)}{\mathbb E_{\mu_{\mathrm{S}}}[1-p_B(x)]}.
\label{eq:app_task_shift}
\end{equation}
Assuming both denominators are positive, the factor $1-p_B(x)$ shifts weight toward tasks the parent often fails. On tasks retained by both rules, the same attempts yield the same solution.

\paragraph{Allocation of a fixed token budget.}
In Table~\ref{tab:exp_data}(b), the teacher solves 456 tasks, including 238 that the parent missed. Each student trains on 298,645 supervised tokens per epoch. Of the 284 trajectories used by \emph{First success}, 134 solve tasks the parent already solved. The remaining 150 correct parent errors and account for 187,278 tokens (62.7\%). \emph{First improvement} uses the entire budget for the 238 corrections. The same number of tokens thus covers 88 more parent errors.

On tasks with partial credit, the parent's score can also change which solution the student sees. A trajectory that beats a low score may fall short of a higher one.

\paragraph{Within-task distribution (Proof of Proposition~\ref{prop:md_tilt}).}
Invalid records receive $\widetilde G=G_{\min}$ and cannot beat any parent return. For valid records $\widetilde G=G$. Hence $\mathbf1_{E_z}=\mathbf1\{b<\widetilde G\}\mathbf1\{\widetilde G\geq g_0(x)\}$. Averaging over the parent's return $b$ gives the joint distribution of tasks and retained trajectories,
\begin{equation}
\begin{aligned}
\bar q_K^X(dx,d\bar\tau)&=\frac{\nu(dx)}{c_K}\bar P_T(d\bar\tau\mid x)\,\omega_{K,x}(\widetilde G),\\
\omega_{K,x}(g)&=\mathbf1\{g\geq g_0(x)\}\int_{b<g}w_K(x,b)\rho_k(db\mid x).
\end{aligned}
\label{eq:app_tilt_joint}
\end{equation}
Since $p_Tw_K=\alpha_K$, the expected weight under $\bar P_T$ is $a_K(x)$. Dividing by the task marginal in Equation~\eqref{eq:md_sampling_quantities} proves the stated formula. Dropping private flags gives the public laws $q_K(dz,d\tau)$ and $q_K^X(dx,d\tau)$, with likelihood ratio relative to the teacher on a covered task
\[
\frac{q_K(\tau\mid x)}{P_{\pi_T}(\tau\mid x)}
=\frac{\mathbb E_{\bar P_T}[\omega_{K,x}(\widetilde G)\mid x,\tau]}{a_K(x)}
\quad\text{on teacher support.}
\]
For independent copies $Y,Y'$ of the teacher's validity-adjusted return on $x$, monotonicity gives $(Y-Y')(\omega_{K,x}(Y)-\omega_{K,x}(Y'))\geq0$. Taking expectations and dividing by $2a_K(x)$ gives

\begin{equation}
\mathbb E_{q_K}[G\mid x]-\mathbb E_{\bar P_T}[\widetilde G\mid x]
=\frac{\operatorname{Cov}_{\bar P_T}\bigl(\widetilde G,\omega_{K,x}(\widetilde G)\bigr)}{a_K(x)}\geq0.
\label{eq:app_bonus_covariance}
\end{equation}

This covariance measures how much selection raises the mean return on a given task. We now examine how that return changes when the teacher has more attempts.

\newpage
\subsubsection{Retry budget and selected return}
\label{app:md_budget}

Suppose an attempt qualifies with probability $0<p<1$. By Lemma~\ref{lem:md_first_hit}, the probability that none of $K$ independent attempts qualifies is $(1-p)^K$. Keeping this probability at or below $\delta\in(0,1)$ requires at least $\lceil\log(1/\delta)/[-\log(1-p)]\rceil$ attempts.

\paragraph{Return distribution.}
For a fixed $(x,b)$, the return of the first qualifying attempt has the same distribution for every $K$. When $b$ varies, a larger budget gives the teacher more chances to beat high parent scores. For every covered task $x$ and bounded nondecreasing function $f$,
\[
\mathbb E_{q_{K+1}}[f(G)\mid x]\geq\mathbb E_{q_K}[f(G)\mid x].
\]
The chance of missing, $u_b=1-p_T(x,b)$, is nondecreasing in $b$. So is $w_{K+1}/w_K=1+u_b^K/(1+u_b+\cdots+u_b^{K-1})$. To see this, divide by $u_b^K$ for $u_b>0$ and use continuity at zero. In Equation~\eqref{eq:md_tilt}, $\omega_{K+1,x}(g)/\omega_{K,x}(g)$ averages this ratio over $b<g$ with weights $w_K(x,b)\rho_k(db\mid x)$. The average is nondecreasing in $g$ wherever defined. Since both targets have the same support, the covariance argument in Equation~\eqref{eq:app_bonus_covariance} proves the claim. For binary returns both sides equal $f(1)$. The transfer error can still vary with $K$.

\paragraph{Partial-credit example.}
Suppose all trajectories on a task are valid and returns take values $0$, $0.5$ and $1$. Set $g_0=0.5$ and $K=10$. The parent assigns probabilities $(0.60,0.35,0.05)$ to these returns and the validity-adjusted teacher assigns $(0.45,0.30,0.25)$. Only teacher returns above the parent's score can qualify.
\par\smallskip
\begingroup
\renewcommand{\arraystretch}{1.15}
\begin{tabular*}{\linewidth}{@{\extracolsep{\fill}}cccrr@{}}
\toprule
Parent score $b$ & $\Pr(b\mid x)$ & Admissible returns & $p_T(x,b)$ & $w_{10}(x,b)$\\
\midrule
$0$   & $0.60$ & $\{0.5,1\}$ & $0.55$ & $1.8176$\\
$0.5$ & $0.35$ & $\{1\}$     & $0.25$ & $3.7747$\\
$1$   & $0.05$ & $\varnothing$ & $0$  & $10.0000$\\
\bottomrule
\end{tabular*}
\endgroup
\par\smallskip
A return of $0.5$ beats only $b=0$. A return of $1$ also beats $b=0.5$. Equation~\eqref{eq:app_tilt_joint} therefore gives
\[
\begin{aligned}
\omega_{10,x}(0)&=0,\qquad
\omega_{10,x}(0.5)=0.60\,w_{10}(x,0)\approx1.0905,\\
\omega_{10,x}(1)&=\omega_{10,x}(0.5)+0.35\,w_{10}(x,0.5)\approx2.4117.
\end{aligned}
\]
The normalizer is $a_{10}(x)=0.30\,\omega_{10,x}(0.5)+0.25\,\omega_{10,x}(1)\approx0.9301$. Dividing each weighted teacher probability by $a_{10}(x)$ gives the last row. For $K=1$, $\omega_{1,x}(0.5)=0.60$ and $\omega_{1,x}(1)=0.95$.
\par\smallskip
\begingroup
\renewcommand{\arraystretch}{1.15}
\begin{tabular*}{\linewidth}{@{\extracolsep{\fill}}lrrrr@{}}
\toprule
Distribution & $G=0$ & $G=0.5$ & $G=1$ & Mean return\\
\midrule
Parent & $0.6000$ & $0.3500$ & $0.0500$ & $0.2250$\\
Teacher & $0.4500$ & $0.3000$ & $0.2500$ & $0.4000$\\
Selected target, $K=1$ & $0$ & $0.4311$ & $0.5689$ & $0.7844$\\
Selected target, $K=10$ & $0$ & $0.3518$ & $0.6482$ & $0.8241$\\
\bottomrule
\end{tabular*}
\endgroup
\par\smallskip
With more attempts, the teacher is more likely to beat a parent score of $b=0.5$. Only a perfect score can do so. This explains why the fraction of perfect scores in the training data rises with $K$.

We return to this example in Appendix~\ref{app:md_binary} to compare the returns recorded in the training data with those the student earns by repeating the selected actions.

\newpage
\subsection{Distillation and the Transfer Gap}
\subsubsection{The SFT objective and the initial gradient}
\label{app:md_projection}
\label{app:md_conditioning}
\label{app:md_gradient}

For each task and parent score, selection keeps only valid improvements. We first consider a student that learns from every action in these trajectories after the hints are removed.

\begin{mdlemma}[KL projection onto admissible improvements]\label{lem:md_conditioning}
Fix $z=(x,b)$, let $P_T=\bar P_T(\cdot\mid x)$, and assume $p=P_T(E_z)>0$. Among all record distributions $q\ll P_T$ satisfying $q(E_z)=1$, the unique minimizer of $D_{\mathrm{KL}}(q\Vert P_T)$ is the conditional law $P_T(\cdot\mid E_z)$.
\end{mdlemma}
\begin{proof}
Any $q$ with $q(E_z)=1$ is supported on $E_z$, where $P_T(\tau)=pP_T(\tau\mid E_z)$. Thus $D_{\mathrm{KL}}(q\Vert P_T)=D_{\mathrm{KL}}(q\Vert P_T(\cdot\mid E_z))-\log p$, which is uniquely minimized with value $-\log p$ at $q=P_T(\cdot\mid E_z)$.
\end{proof}

We can also recover this conditional distribution by rewarding improvements while penalizing departures from the teacher~\citep{levine2018inference,peng2019awr,abdolmaleki2018mpo}. Maximizing $\eta q(E_z)-D_{\mathrm{KL}}(q\Vert P_T)$ gives $q_\eta\propto P_T\exp(\eta\mathbf1_{E_z})$. As $\eta\to\infty$, this distribution converges to $P_T(\cdot\mid E_z)$.

\paragraph{Likelihood after memory removal.} With all generated tokens supervised, the trajectory likelihood factors into observation and token probabilities,
\begin{equation}
P_{\pi_\theta}(\tau\mid x)
=\kappa_x(\tau)\prod_{j\in\mathcal I(\tau)}\pi_\theta(y_j\mid h_j^{-M}),
\label{eq:app_factorization}
\end{equation}
where $\kappa_x(\tau)=\kappa_x(o_0)\prod_{t<T}\kappa_x(o_{t+1}\mid h_t,a_t)$ is independent of $\theta$. For gradients we assume fixed support, differentiable log probabilities and interchangeability of differentiation and expectation.

\paragraph{Forward KL projection.}
Let $\varepsilon_x(\theta)=D_{\mathrm{KL}}(q_K(\cdot\mid x)\Vert P_{\pi_\theta}(\cdot\mid x))$ on covered tasks and $\varepsilon_K^X(\theta)=\mathbb E_{\mu_{K,X}}\varepsilon_x(\theta)$. Substituting these definitions into the objective gives

\begin{equation}
\begin{aligned}
\varepsilon_K^X(\theta)
&=\mathbb E_{q_K^X}\bigl[\log q_K(\tau\mid x)-\log P_{\pi_\theta}(\tau\mid x)\bigr]
=\ell_K(\theta)-C_K^X,\\
C_K^X&=H_{q_K^X}(\tau\mid X)+\mathbb E_{q_K^X}\log\kappa_X(\tau),
\end{aligned}
\label{eq:app_projection_expansion}
\end{equation}
where $\ell_K(\theta)=-\mathbb E_{(x,\tau)\sim q_K^X}\sum_{j\in\mathcal I(\tau)}\log\pi_\theta(y_j\mid h_j^{-M})$. Since $C_K^X$ is constant in $\theta$, minimizing the SFT loss also minimizes the forward KL divergence.\par

The student never sees the parent's score $b$. Keeping $b$ in the target adds a term independent of $\theta$. Writing $B$ for this score, the KL chain rule gives
\begin{equation}
\varepsilon_K^Z(\theta)=I_{q_K}(\tau;B\mid X)+\varepsilon_K^X(\theta),
\label{eq:app_reference_marginal}
\end{equation}
where $\varepsilon_K^Z(\theta)=D_{\mathrm{KL}}(q_K(z,\tau)\Vert\mu_K(z)P_{\pi_\theta}(\tau\mid x))$.

\paragraph{Effect of memory on the initial gradient.}
For fixed $z=(x,b)$, compare the teacher's attempts with fresh attempts by the unaided parent. Only the teacher's attempts require retrieval. Both must improve on the same parent score. For $i\in\{T,B\}$, let $\alpha_i$ be the retention probability and $v_i$ the mean of $\nabla_\theta\log P_{\pi_\theta}(\tau\mid x)|_{\theta=\theta_k}$ given retention. Set $v_i=0$ if $\alpha_i=0$. For the teacher, \mbox{$\alpha_T=\alpha_K(z)$}. Differentiating the loss under Equation~\eqref{eq:app_joint_selected} gives $-\nabla\ell_K(\theta_k)=\mathbb E_{\rho_k}[\alpha_T v_T]/c_K$. Before normalization, the change in the contribution from $z$ is
\[
\alpha_Tv_T-\alpha_Bv_B
=\underbrace{(\alpha_T-\alpha_B)v_B}_{\text{change in retention probability}}
+\underbrace{\alpha_T(v_T-v_B)}_{\text{change in mean gradient per example}}.
\]
Memory can thus change both the frequency of a task and the actions it contributes to SFT.

\newpage
\subsubsection{Student return and transfer error}
\label{app:md_transfer}
\label{app:md_full}

The SFT objective weights tasks by how often they supply an example. We evaluate the student on the full task distribution $\nu$. To compare the two, Theorem~\ref{thm:md_selection_transfer} uses $q_K$ on covered tasks and the parent elsewhere. Let $B_G=G_{\max}-G_{\min}>0$ and assume finite expectations and entropies.

\begin{mdlemma}[Total variation bound for expected returns]\label{lem:md_tv}
For any two laws $P,Q$ on a countable set and $G$ taking values in $[G_{\min},G_{\max}]$,
\begin{equation}
|\mathbb E_PG-\mathbb E_QG|
\leq B_G\operatorname{TV}(P,Q)
\leq B_G\min\Bigl\{1,\sqrt{D_{\mathrm{KL}}(P\Vert Q)/2}\Bigr\},
\label{eq:app_tv}
\end{equation}
where $\operatorname{TV}(P,Q)=\sup_A|P(A)-Q(A)|$.
\end{mdlemma}
\begin{proof}
Let $f=(G-G_{\min})/B_G\in[0,1]$. Then
$|\mathbb E_Pf-\mathbb E_Qf|=|\int_0^1[P(f>u)-Q(f>u)]du|\leq\operatorname{TV}(P,Q)$. Multiplying by $B_G$ gives the first inequality. The second follows from $\operatorname{TV}\leq1$ and Pinsker's inequality (obtained by applying the log-sum inequality to \mbox{$A=\{P>Q\}$} and $A^c$, which yields \mbox{$D_{\mathrm{KL}}(P\Vert Q)\geq d_{\mathrm{Bern}}(P(A)\Vert Q(A))\geq2(P(A)-Q(A))^2$}).
\end{proof}

\begin{proof}[Proof of Theorem~\ref{thm:md_selection_transfer}]
The reference return cancels when we subtract the two terms in Equation~\eqref{eq:md_transfer_terms}, leaving $J_\nu(\pi_\theta)-J_\nu(\pi_T)$. Substituting into Equation~\eqref{eq:md_gain} gives Equation~\eqref{eq:md_selection_transfer}. Averaging Lemma~\ref{lem:md_tv} over tasks gives
\[
|\Lambda_k(\theta)|\leq B_G\,\mathbb E_{x\sim\nu}\operatorname{TV}
\bigl(P_k^\star(\cdot\mid x),P_{\pi_\theta}(\cdot\mid x)\bigr)=B_G\,d_k(\theta),
\]
which gives the lower bound in Equation~\eqref{eq:md_student_teacher}.
\end{proof}

\paragraph{Imitation without selection.}
If we train on the teacher's full distribution, the reference is $P_k^\star=P_{\pi_T}$ and $\Delta_k^{\mathrm{net}}=0$. Exact imitation then matches the teacher's return. For an approximate match, Lemma~\ref{lem:md_tv} and Jensen's inequality give
\begin{equation}
|J_\nu(\pi_\theta)-J_\nu(\pi_T)|\le B_G\sqrt{\tfrac12\mathbb E_\nu
D_{\mathrm{KL}}(P_{\pi_T}(\cdot\mid x)\Vert P_{\pi_\theta}(\cdot\mid x))}.
\label{eq:app_full_transfer}
\end{equation}

\paragraph{Components of the net selection gain.}
We next relate the local gain in Proposition~\ref{prop:md_tilt} to the net gain in Theorem~\ref{thm:md_selection_transfer}. For each $x$, write $m_B(x)=\mathbb E_{\pi_B}[G\mid x]$ and $\widetilde m_T(x)=\mathbb E_{\bar P_T}[\widetilde G\mid x]$. On covered tasks let $m_q(x)=\mathbb E_{q_K}[G\mid x]$. Adding and subtracting the validity-adjusted teacher return gives
\begin{equation}
\Delta_k^{\mathrm{net}}
=\underbrace{\mathbb E_\nu[\mathbf1_{\mathcal X_K^+}(m_q-\widetilde m_T)]}_{\Delta_k^{\mathrm{sel}}}
+\underbrace{\mathbb E_\nu[\mathbf1_{\mathcal X_K^0}(m_B-\widetilde m_T)]}_{\Delta_k^0}
-\underbrace{\mathbb E_{\nu,\bar P_T}[G-\widetilde G]}_{\delta_k^V}.
\end{equation}
On covered tasks, selection raises or preserves the validity-adjusted return ($\Delta_k^{\mathrm{sel}}\geq0$, Proposition~\ref{prop:md_tilt}). The net gain can be smaller. On uncovered tasks the parent may trail the teacher, and the teacher may earn credit even on invalid attempts. The gain of the reference over the parent is
\[
\Gamma_K=J_\nu(P_k^\star)-J_\nu(\pi_B)=\mathbb E_\nu[\mathbf1_{\mathcal X_K^+}(m_q-m_B)].
\]

\paragraph{Binary task coverage.}
For $G\in\{0,1\}$, $g_0=1$ and $B_G=1$, every selected trajectory earns one. Retention requires a parent failure, so $a_K(x)\leq 1-p_B(x)$. Summing over tasks gives
\[
\Gamma_K=\mathbb E_\nu[\mathbf1_{\mathcal X_K^+}(1-p_B)]\geq c_K,\qquad
J_\nu(\pi_\theta)-J_\nu(\pi_B)=\Gamma_K-\Lambda_k(\theta)\geq c_K-d_k(\theta).
\]
We next relate $d_k(\theta)$ to the loss the student minimizes during distillation.

\newpage
\subsubsection{Transfer under full and masked supervision}
\label{app:md_token_transfer}
\label{app:md_coverage_transfer}

The SFT loss weights tasks by how often they enter training. The transfer gap weights them by how often they occur at evaluation. We account for this difference before turning to the tokens that receive supervision within each trajectory.

\paragraph{Task coverage.}
Theorem~\ref{thm:md_selection_transfer} uses $q_K$ as the reference on covered tasks and the parent elsewhere. These two groups contribute separately to $d_k(\theta)=d_K^+(\theta)+d_K^0(\theta)$,
\begin{equation}
\begin{aligned}
d_K^+(\theta)&=\mathbb E_{x\sim\nu}\big[\mathbf1_{\mathcal X_K^+}(x)\operatorname{TV}(q_K(\cdot\mid x),P_{\pi_\theta}(\cdot\mid x))\big],\\
d_K^0(\theta)&=\mathbb E_{x\sim\nu}\big[\mathbf1_{\mathcal X_K^0}(x)\operatorname{TV}(P_{\pi_B}(\cdot\mid x),P_{\pi_\theta}(\cdot\mid x))\big].
\end{aligned}
\end{equation}
On $\mathcal X_K^+$, Equation~\eqref{eq:md_sampling_quantities} gives $\nu(dx)=c_K\mu_{K,X}(dx)/a_K(x)$. Write $\sigma_K=\nu(\mathcal X_K^+)$. Applying Pinsker's inequality on each task and then Cauchy--Schwarz across tasks gives
\begin{equation}
d_K^+(\theta)\leq\mathbb E_\nu[\mathbf1_{\mathcal X_K^+}\sqrt{\varepsilon_x(\theta)/2}]\leq\sqrt{\frac{c_K\sigma_K}{2}\,\mathbb E_{x\sim\mu_{K,X}}\frac{\varepsilon_x(\theta)}{a_K(x)}}.
\end{equation}
The factor $1/a_K(x)$ gives more weight to errors on tasks that rarely enter training. On tasks with $a_K(x)=0$, the selected data provide no direct supervision.

\paragraph{Token weights.}
We mask replies that fail to parse or reach the generation limit and divide the loss in each minibatch by its number of supervised tokens. Let $q_{\mathrm{tok}}$ denote the resulting distribution over memory-free prefixes $H$ and target tokens $Y$. The expected loss is
\[
-\mathbb E_{q_{\mathrm{tok}}}\log\pi_\theta(Y\mid H)
=H_{q_{\mathrm{tok}}}(Y\mid H)+
\underbrace{\mathbb E_{H\sim q_{\mathrm{tok}}}D_{\mathrm{KL}}\big(q_{\mathrm{tok}}(\cdot\mid H)\Vert\pi_\theta(\cdot\mid H)\big)}_{\varepsilon_{\mathrm{tok}}}.
\]
At evaluation the student also generates tokens that receive no supervision. Let $\gamma$ count every generated token in the selected trajectories, with tasks weighted by $\nu$. For any bounded function $f$ of a prefix and token,
\[
\mathbb E_\gamma f(H,Y)=\bar L^{-1}\mathbb E_{x\sim\nu}\!\left[
\mathbf1_{\mathcal X_K^+}\mathbb E_{\tau\sim q_K(\cdot\mid x)}
\sum_{j\text{ generated}} f(h_j^{-M},y_j)\right].
\]

Here $\bar L$ is the expected number of generated tokens, counting zero for uncovered tasks.

\paragraph{From tokens to trajectories.}
Let $d_{\mathrm{dec}}$ be the TV distance between the model's token distribution and the distribution used for decoding, averaged over prefixes from $\gamma_H$. Let $d_{\mathrm{env}}$ sum the TV distances between the selected and original observation distributions, including the initial observation, averaged over selected histories and weighted by $\nu$ on covered tasks. Then
\[
d_k(\theta)\leq d_K^0(\theta)+d_{\mathrm{env}}+
\bar L\left(2\operatorname{TV}(\gamma,q_{\mathrm{tok}})+\sqrt{\varepsilon_{\mathrm{tok}}/2}+d_{\mathrm{dec}}\right).
\]

To see this, replace the selected trajectory's conditional distributions one at a time, starting at the last step. Each prefix still follows the selected distribution. The common continuation cannot increase TV. Observation terms sum to $d_{\mathrm{env}}$. For tokens, insert $q_{\mathrm{tok}}$ and its prefix marginal paired with $\pi_\theta$ between $\gamma$ and $\gamma_H\pi_\theta$. The two changes in weights cost at most $2\operatorname{TV}(\gamma,q_{\mathrm{tok}})$ by marginalization. Pinsker's inequality and Jensen's inequality bound the middle term by $\sqrt{\varepsilon_{\mathrm{tok}}/2}$. Decoding adds $d_{\mathrm{dec}}$ per token on average.

By Theorem~\ref{thm:md_selection_transfer}, the transfer gap is at most $B_G$ times this upper bound. A small token loss alone gives no guarantee on tasks that never enter training or on actions that receive no supervision.

\newpage
\subsection{Action Values and Policy Improvement}
\label{app:md_action_values}
\subsubsection{Action values along student trajectories}
\label{app:md_action}

Theorem~\ref{thm:md_selection_transfer} compares the student and teacher over full trajectories. The performance difference identity~\citep{kakade2002approximately} relates this gap to their decisions at each step~\citep[Sections 24.4.2 and 25.6.1]{wenrlnotes}.

\paragraph{Teacher continuation values.}
\label{app:md_comparisons}We use the same teacher policy, including its decoding rule, for evaluation and for all continuations. We fix a feasible continuation at histories the teacher never visits and pad completed episodes with absorbing states up to horizon $T$. With $V_T(h_T)=G(h_T)$, the teacher's values at earlier steps are
\[
Q_T(h,a)=\sum_{o'}\kappa_x(o'\mid h,a)V_T(h,a,o'),\qquad
V_T(h)=\sum_a\pi_T(a\mid h)Q_T(h,a).
\]
Let $\pi_K^+(a\mid h)=q_K(a\mid h)$ be the action distribution in selected trajectories. Elsewhere, set $\pi_K^+=\pi_T$. Let $A_K(h)$ be the gain from drawing one action from $\pi_K^+$ and letting the teacher continue. The gain and the student's imitation error are
\begin{equation}
A_K(h)=\mathbb E_{a\sim\pi_K^+(\cdot\mid h)}Q_T(h,a)-V_T(h),\qquad
\epsilon_\theta(h)=\operatorname{TV}\big(\pi_K^+(\cdot\mid h),\pi_\theta(\cdot\mid h)\big).
\label{eq:md_action_gain}
\end{equation}

\begin{mdproposition}[Action selection and policy improvement]
\label{prop:md_action}
Under Equation~\eqref{eq:md_first_hit}, let $W_K(h,a)=\mathbb E_{\bar P_T}[\omega_{K,x}(\widetilde G)\mid h,a]$ be the expected selection weight after action $a$ at $h$. Set $W_K(h,a)=0$ when $\pi_T(a\mid h)=0$. At any history in the selected trajectories, taking moments over $a\sim\pi_T(\cdot\mid h)$ gives
\begin{equation}
\pi_K^+(a\mid h)=\pi_T(a\mid h)\frac{W_K(h,a)}{\mathbb E W_K(h,a)},\qquad
A_K(h)=\frac{\operatorname{Cov}(W_K(h,a),Q_T(h,a))}{\mathbb E W_K(h,a)} .
\label{eq:md_action_tilt}
\end{equation}
Let $s_T(h)=\sup_a Q_T(h,a)-\inf_a Q_T(h,a)$ be the range of action values. If the student and teacher share the initial distribution and environment dynamics, then
\begin{equation}
J_\nu(\pi_\theta)-J_\nu(\pi_T)
\geq \mathbb E_{\nu,\pi_\theta}\!\left[\sum_{t=0}^{T-1}
\big(A_K(h_t)-s_T(h_t)\epsilon_\theta(h_t)\big)\right].
\label{eq:md_policy_bound}
\end{equation}
\end{mdproposition}

\begin{proof}
Proposition~\ref{prop:md_tilt} assigns each teacher trajectory weight $W=\omega_{K,x}(\widetilde G)$. Conditioning on $h$ and then on $a$ as in \citet[Propositions 4.4 and 7.1]{russo2026success} gives
\[
\pi_K^+(a\mid h)=\frac{\mathbb E_T[\mathbf1\{a_t=a\}W\mid h]}{\mathbb E_T[W\mid h]}
=\pi_T(a\mid h)\frac{W_K(h,a)}{\mathbb E_T[W\mid h]} .
\]
Multiplying by $Q_T(h,a)$, summing over actions and subtracting $V_T(h)$ gives the covariance in Equation~\eqref{eq:md_action_tilt}. Let $d_t^\theta$ denote the distribution of histories at turn $t$ under the student. Summing the changes in the teacher's value along each student trajectory gives
\begin{equation}
\begin{aligned}
J_\nu(\pi_\theta)-J_\nu(\pi_T)
&=\mathbb E_{\nu,\pi_\theta}\sum_{t<T}[V_T(h_{t+1})-V_T(h_t)]\\
&=\sum_{t<T}\mathbb E_{h\sim d_t^\theta}\sum_a
(\pi_\theta(a\mid h)-\pi_T(a\mid h))Q_T(h,a)\\
&=\sum_{t<T}\mathbb E_{h\sim d_t^\theta}\big[A_K(h)+e_\theta(h)\big],
\end{aligned}
\label{eq:app_signed_action}
\end{equation}
where $e_\theta(h)=\sum_a(\pi_\theta(a\mid h)-\pi_K^+(a\mid h))Q_T(h,a)$ can have either sign. Applying Lemma~\ref{lem:md_tv} to $Q_T(h,\cdot)$ gives $|e_\theta(h)|\leq s_T(h)\epsilon_\theta(h)$, proving the bound.
\end{proof}

The bound averages over histories the student visits. At histories absent from the selected trajectories, $A_K(h)=0$ and $\epsilon_\theta(h)$ compares the student directly with the teacher.

\newpage
\subsubsection{Binary success and partial credit}
\label{app:md_binary}

\begin{mdcorollary}[Sufficient condition for improvement on binary tasks]
\label{cor:md_binary}
Under the assumptions of Proposition~\ref{prop:md_action}, suppose $G\in\{0,1\}$, $g_0=1$ and every teacher success is valid. The gain from changing one action at history $h$ is
\[
A_K(h)=
\begin{cases}
\operatorname{Var}_{a\sim\pi_T(\cdot\mid h)}[Q_T(h,a)]/V_T(h) & \text{if } q_K(h)>0,\\
0 & \text{otherwise},
\end{cases}
\]
where $q_K(h)$ is the probability that a selected trajectory reaches $h$. The student surpasses the teacher if
\[
\mathbb E_{\nu,\pi_\theta}\!\left[\sum_{t<T} A_K(h_t)\right]
>
\mathbb E_{\nu,\pi_\theta}\!\left[\sum_{t<T} s_T(h_t)\epsilon_\theta(h_t)\right].
\]
\end{mdcorollary}

\begin{proof}
On a fixed task, every successful teacher trajectory has the same selection weight and every failure has weight zero. At a history in the selected trajectories, $V_T(h)>0$. Conditioning on success in Equation~\eqref{eq:md_action_tilt} gives
\[
\pi_K^+(a\mid h)=\pi_T(a\mid h)\frac{Q_T(h,a)}{V_T(h)},\qquad
A_K(h)=\frac{\mathbb E_{\pi_T}[Q_T(h,a)^2]}{V_T(h)}-V_T(h).
\]
Since $V_T(h)=\mathbb E_{\pi_T}Q_T(h,a)$, the second identity gives Equation~\eqref{eq:md_binary_action}. The stated inequality makes the lower bound in Equation~\eqref{eq:md_policy_bound} positive.
\end{proof}

Appendix~\ref{app:md_transfer_study} estimates the gain at individual decisions.

\paragraph{Imitation error in a two-action example.}
Suppose the teacher chooses two actions with equal probability. They succeed with probabilities $0.8$ and $0.2$. The better action accounts for $80\%$ of successes, so selection raises the success rate from $0.5$ to $0.68$. The action values differ by $0.6$. Thus a TV distance below $0.18/0.6=0.3$ from the selected policy suffices to beat the teacher. A student that chooses the better action with probability $0.7$ succeeds in $62\%$ of its attempts.

\paragraph{Exclusion of invalid successes.}
At a selected history let $r=\Pr_T(\mathrm{valid}=1\mid h,G=1)$, and let $\pi^{\mathrm v}$ and $\pi^{\mathrm i}$ be the action distributions given valid and invalid successes. The success-conditioned policy is $r\pi^{\mathrm v}+(1-r)\pi^{\mathrm i}$, while $\pi_K^+=\pi^{\mathrm v}$. Subtracting their expected values yields
\[
A_K(h)=\frac{\operatorname{Var}_{a\sim\pi_T}Q_T(h,a)}{V_T(h)}
+(1-r)\big(\mathbb E_{\pi^{\mathrm v}}Q_T(h,a)-\mathbb E_{\pi^{\mathrm i}}Q_T(h,a)\big).
\]
The correction vanishes when $r=1$. Otherwise its sign depends on which successes we exclude. For graded returns, we use the covariance in Proposition~\ref{prop:md_action}.

\paragraph{Partial credit under stochastic outcomes.}
In the example from Appendix~\ref{app:md_budget}, suppose the teacher takes a safe action with probability $0.30$ and a risky one otherwise. The safe action earns $1/2$. The risky one earns one with probability $5/14$ and zero otherwise. The teacher averages $0.40$. The safe action accounts for a fraction $m_K=q_K(G=1/2\mid x)$ of selected trajectories. Repeating the risky action still succeeds with probability $5/14$, so on this task we have
\[
\mathbb E_{q_K}G=1-\tfrac12 m_K,\qquad
J_\nu(\pi_K^+)=\tfrac12 m_K+\tfrac5{14}(1-m_K)
\]
As $K$ rises from 1 to 10, $m_K$ falls from $0.4311$ to $0.3518$. The selected trajectories earn more on average ($0.7844$ to $0.8241$), yet the policy that imitates their actions earns less ($0.4187$ to $0.4074$). Selection retains the risky action only when it succeeds.

\newpage
\paragraph{Action and observation distributions.}
The same distinction holds for longer trajectories. On a covered task, let $q_x=q_K(\cdot\mid x)$ and $P_{\pi_\theta,x}=P_{\pi_\theta}(\cdot\mid x)$. The KL chain rule separates the contributions of actions and observations,
\begin{equation}
\begin{aligned}
D_{\mathrm{KL}}(q_x\Vert P_{\pi_\theta,x})
={}&D_{\mathrm{KL}}\bigl(q_x(o_0)\Vert\kappa_x(o_0)\bigr)
+\sum_t\mathbb E_{q_x}D_{\mathrm{KL}}\bigl(q_x(a_t\mid h_t)\Vert\pi_\theta(a_t\mid h_t)\bigr)\\
&+\sum_t\mathbb E_{q_x}D_{\mathrm{KL}}\bigl(q_x(o_{t+1}\mid h_t,a_t)\Vert\kappa_x(o_{t+1}\mid h_t,a_t)\bigr).
\end{aligned}
\label{eq:app_environment_residual}
\end{equation}

Only the action term depends on $\theta$. With fixed initial observations and deterministic transitions and observations, matching the selected actions recovers $q_x$. Otherwise, the same actions can lead to different observations when the student repeats them.

\subsection{Gains Across Iterations}
\label{app:md_empirical}

A student can improve on the parent even if the teacher still scores higher. We accept the student once its validation gain over the parent meets the required margin. If no student qualifies, we retain the current weights and carry the accumulated memory forward.

\paragraph{Expected gain per iteration.}
Let $\mathcal T_k$ be the event that a teacher qualifies and let $I_k$ indicate student acceptance. If either check fails, the parent keeps its weights. Write $J_k$ for the parent's population return and $J_k^{\mathrm{out}}$ for the student's return when $I_k=1$. Then
\[
\mathbb E[J_{k+1}-J_k]=
\Pr(\mathcal T_k)\Pr(I_k=1\mid\mathcal T_k)
\mathbb E[J_k^{\mathrm{out}}-J_k\mid I_k=1],
\]
with zero gain if no student can qualify. The first two factors give the probability of updating the parent. The last term measures how much an accepted student improves on the parent on average. Theorem~\ref{thm:md_selection_transfer} separates this improvement into the teacher's gain from memory and the student's gain over the teacher. Figure~\ref{fig:exp_teacher_student} tracks both on the validation set. The student's Valid SR exceeds the teacher's in 30 of 38 accepted updates.

\paragraph{Cumulative return.}
Let $J_{d,k}$ denote the parent return for method $d$ before iteration $k$, padding a stopped run by leaving its policy unchanged. If methods 1 and 0 share an initial parent, their final returns differ by the sum of their gains across iterations,
\[
\mathbb E[J_{1,m}-J_{0,m}]=
\sum_{k=0}^{m-1}\mathbb E[(J_{1,k+1}-J_{1,k})-(J_{0,k+1}-J_{0,k})].
\]
This explains why the two comparisons in Table~\ref{tab:exp_data} answer different questions. Panel (b) isolates the effect of selection by fixing the teacher and token budget. In panel (a), the student trained in one iteration can become the teacher in the next once it has access to memory. The final scores include the effects of these later changes.

\paragraph{Validation headroom.}

Suppose each policy has a fixed validation score $\widehat J_C(\pi)$ on $C$. Let $J_{C,\max}$ denote its maximum possible value, equal to $G_{\max}$ when validation uses the training return. For the parent $\pi_B^{(k)}$, write $\widehat H_{C,k}=J_{C,\max}-\widehat J_C(\pi_B^{(k)})$. If $I_k=1$, Equation~\eqref{eq:md_student_gate} gives $\widehat J_C(\pi_B^{(k+1)})-\widehat J_C(\pi_B^{(k)})\geq\rho_S\widehat H_{C,k}$. Otherwise $\theta_{k+1}=\theta_k$. Hence $\widehat H_{C,k+1}\leq(1-\rho_SI_k)\widehat H_{C,k}$. Applying this inequality over $K_{\mathrm{stop}}$ iterations bounds the remaining validation gap,
\begin{equation}
\widehat H_{C,K_{\mathrm{stop}}}\leq\widehat H_{C,0}\prod_{k<K_{\mathrm{stop}}}(1-\rho_SI_k).
\label{eq:app_headroom}
\end{equation}
After $n$ accepted updates, at most $(1-\rho_S)^n\widehat H_{C,0}$ of the initial gap remains under fixed validation scores. In practice, we reevaluate the parent each iteration, so its measured score can fluctuate.

\clearpage
\section{MemDist Implementation}
\label{app:method_details}
\subsection{Algorithm and Training Schedule}
\label{app:md_algorithm}\label{app:states}\label{app:complete_algorithm}
In Algorithm~\ref{alg:md_complete}, the first candidate teacher $\pi_{T,r}$ to pass validation becomes $\pi_T$. If $D_k^{\mathrm{imp}}$ contains at least one trajectory, we start a single SFT run. We pause to evaluate the student and resume with the same optimizer, learning-rate schedule and random number generator state. Table~\ref{tab:md_schedule} and Appendix~\ref{app:training_configurations} give the settings.

\begin{table}[!htbp]
\centering\small
\caption{MemDist schedule on ALFWorld, WebShop, and ScienceWorld.}
\label{tab:md_schedule}
\begin{tabular}{@{}ll@{}}
\toprule
Component & Setting\\\midrule
Parent reference & 1 memory-free attempt per selection task\\
Trajectory selection & First valid improvement in at most $K=10$ attempts\\
Teacher checks & Discovery stages $5,6,7,8$\\
Acceptance thresholds $\rho_T$ / $\rho_S$ & $0.05$ / $0.05$ ($0.10$ / $0.05$ on ALFWorld-9B and -35B-A3B)\\
Student checks & Cumulative epochs $5,7,9,11$\\
Parameter update & Full-parameter FSDP with assistant-only NLL\\
Optimizer & AdamW\\
Learning rate / schedule & $4\times10^{-6}$ / cosine over 11 epochs\\
Warmup ratio / gradient clipping & $0.05$ / $5$\\
Global batch / decision microbatch & 8 trajectories per step / $1$\\
Validation & Three attempts per task for each policy\\
Maximum iterations / patience & 10 iterations / 2 without an accepted student\\\bottomrule
\end{tabular}
\end{table}

\begin{algorithm}[!htb]
\small
\caption{MemDist}
\label{alg:md_complete}
\begin{algorithmic}[1]
\Require Base model $\pi_B^{(0)}$; training batches $B_{k,r}$; validation set $C$; test tasks
\Require Discovery routine $\mathcal D$; acceptance thresholds $\rho_T,\rho_S$; floor $g_0$; attempt budget $K$
\State $\pi\gets\pi_B^{(0)}$; $W\gets\varnothing$; $n_{\mathrm{miss}}\gets0$
\For{$k=0,\ldots,9$}
  \State $\pi_B\gets\pi$; $I_k\gets0$; $\pi_T\gets\mathrm{None}$; $b_C\gets\mathrm{None}$
  \For{$r=1,\ldots,8$} \Comment{discovery with fixed parameters}
    \State $W\gets\operatorname{Discover}_{\mathcal D}(\pi_B,W;B_{k,r})$
    \If{$r\in\{5,6,7,8\}$}
      \If{$b_C=\mathrm{None}$}
        \State $b_C\gets\operatorname{Evaluate}(\pi_B,C;\mathrm{memory}=\mathrm{off})$; $H\gets J_{C,\max}-b_C$
      \EndIf
      \If{$H=0$} \State \Return test evaluation of $\pi$ without memory \EndIf
      \State $(M_{k,r},\pi_{T,r})\gets\operatorname{FreezeTeacher}(\pi_B,W)$
      \If{$\operatorname{Evaluate}(\pi_{T,r},C)-b_C\geq\rho_T H$} \Comment{teacher acceptance}
        \State $(M_k,\pi_T)\gets(M_{k,r},\pi_{T,r})$; \textbf{break}
      \EndIf
    \EndIf
  \EndFor
  \State $\overline M_k\gets M_k$ if $\pi_T\neq\mathrm{None}$, otherwise $\operatorname{Freeze}(W)$
  \If{$\pi_T\neq\mathrm{None}$}
    \State $D_k^{\mathrm{imp}}\gets\varnothing$
    \For{each selection task $x$} \Comment{first-improvement selection}
      \State $\tau^B\gets\operatorname{Rollout}(\pi_B,x;\mathrm{memory}=\mathrm{off})$; $b\gets G(\tau^B)$
      \For{$j=1,\ldots,K$}
        \State $\tau^T\gets\operatorname{Rollout}(\pi_T,x)$
        \If{$\mathrm{valid}(\tau^T)=1$ \textbf{and} $G(\tau^T)>b$ \textbf{and} $G(\tau^T)\geq g_0(x)$}
          \State $D_k^{\mathrm{imp}}\gets D_k^{\mathrm{imp}}\cup\{(x,b,\tau^T)\}$; \textbf{break}
        \EndIf
      \EndFor
    \EndFor
    \If{$D_k^{\mathrm{imp}}\neq\varnothing$}
      \State Initialize one SFT run from $\pi_B$ on memory-free decision examples of $D_k^{\mathrm{imp}}$
      \For{$e\in\{5,7,9,11\}$}
        \State Continue assistant-only SFT to cumulative epoch $e$
        \State $\widetilde\pi\gets\operatorname{ExportAndReload}(\pi_{\theta_k^{(e)}})$
        \If{$\operatorname{Evaluate}(\widetilde\pi,C;\mathrm{memory}=\mathrm{off})-b_C\geq\rho_S H$} \Comment{student acceptance}
          \State $\pi\gets\widetilde\pi$; $I_k\gets1$; \textbf{break}
        \EndIf
      \EndFor
    \EndIf
  \EndIf
  \State $n_{\mathrm{miss}}\gets0$ if $I_k=1$, otherwise $n_{\mathrm{miss}}+1$
  \If{$n_{\mathrm{miss}}\geq2$ \textbf{or} $k=9$} \textbf{break} \EndIf
  \State $W\gets\operatorname{RetainAndReset}(\overline M_k)$
\EndFor
\State Evaluate $\pi$ on test tasks without memory; \Return $\pi$
\end{algorithmic}
\end{algorithm}

\subsection{Training Procedure}
\label{app:execution}
\paragraph{Discovery and teacher acceptance.}
At fixed weights $\theta_k$, we compare the unaided parent and teacher candidates on $C$ at discovery stages $5,6,7,8$, with three attempts per task for each policy. We freeze the first snapshot that meets Equation~\eqref{eq:md_teacher_gate}, including its retrieval, prompt, parsing and decoding settings. Validation tasks never enter memory or the SFT data.

\paragraph{First-improvement selection.}\label{app:md_stop}
For each discovery task, the parent makes one unaided attempt. We keep the teacher's first valid improvement under Equation~\eqref{eq:md_event} without a diversity filter. We check that the teacher used a retrieved memory and that at least one decision remains eligible for supervision after memory removal.

\paragraph{Distillation and student acceptance.}
We remove the hints and train the student to produce each reply through its end-of-turn token. We mask replies that fail to parse or reach the token limit. We use FSDP and AdamW with eight trajectories per batch, one per GPU, and divide the loss by the number of supervised tokens in the batch. We follow Table~\ref{tab:md_schedule}, with a learning rate of $10^{-5}$ on AutomationBench. If no example qualifies, we skip SFT. Otherwise we evaluate without memory at epochs $5,7,9,11$ and accept the first checkpoint that meets Equation~\eqref{eq:md_student_gate}.

\paragraph{Memory retention and stopping criteria.}
\label{app:cost_accounting}
We carry forward the accepted teacher's memory or, if none qualifies, the last snapshot. We keep its text, keys, embeddings and sources, and reset utility estimates, visit counts and retrieval statistics. Each iteration counts toward the limit of ten, even without a weight update. We stop after two consecutive iterations without an accepted student or when the parent reaches the maximum validation score ($\widehat H_{C,k}=0$). Appendix~\ref{app:cost_model} describes how we measure cost.
\clearpage
\subsection{Memory Discovery with MemRL}
\label{app:memory_lifecycle}\label{app:memrl_discovery}\label{app:teacher}
\begingroup\rightskip=0pt plus 1.0em\relax
During discovery, MemRL~\citep{zhang2026memrl} estimates how well the agent performs on task $x$ when it uses memory $m$. Let $U_{k,r}(x,m)$ denote this expected return. After each use of $m$, MemRL updates its estimate $Q^{\mathrm{use}}$ from the observed return,
\begin{equation}
U_{k,r}(x,m)=\mathbb E\bigl[G(\tau)\mid x,\ m\text{ used},\ \pi_B,W_{k,r},R_{k,r}\bigr],
\qquad
Q_{n+1}^{\mathrm{use}}=Q_n^{\mathrm{use}}+\eta_n\bigl(Y_n-Q_n^{\mathrm{use}}\bigr),
\label{eq:app_utility_update}
\end{equation}
where $Y_n$ is the return on the $n$-th use of $m$ and $\eta_n$ is the step size. MemRL retrieves candidates by semantic similarity, then ranks them by relevance and rescaled utility. On ALFWorld, WebShop and AutomationBench, we keep entries within 1.0 point of the highest score, up to a fixed limit. On WebShop the limit is two entries for 9B and 27B and one for 35B-A3B. On ScienceWorld we rerank four candidates and use up to two. The retrieval distribution $R_{k,r}(S\mid h,M_{k,r})$ in Equation~\eqref{eq:md_teacher} becomes a point mass for deterministic top-$k$ retrieval. Even with fixed retrieval and memory, decoding and environment randomness can change the trajectory.\par
\endgroup

\section{Benchmarks, Baselines, and Evaluation}
\label{app:eval}

\subsection{Benchmarks}
\label{app:benchmarks}

We evaluate MemDist on four interactive benchmarks covering household tasks, online shopping, laboratory experiments, and cross-application API workflows~(Table~\ref{tab:app_benchmarks}).

\begin{table}[!htbp]
\centering\footnotesize
\setlength{\tabcolsep}{3.5pt}
\caption{Task counts and success criteria for the four benchmarks. We reserve Valid for model selection and Test for final evaluation. Neither split contributes training tasks.}
\label{tab:app_benchmarks}
\begin{tabular*}{\linewidth}{@{\extracolsep{\fill}}llrrrl@{}}
\toprule
Benchmark & Domain & Train & Valid & Test & Reward (SR criterion)\\
\midrule
ALFWorld~\citep{shridhar2021alfworld} & Embodied household & 3553 & 140 & 134 & Binary $\{0,1\}$ ($G{=}1$)\\
WebShop~\citep{yao2022webshop} & Online shopping & 6311 & 128 & 109 & Continuous $[0,1]$ ($G{=}1.0$)\\
ScienceWorld~\citep{wang2022scienceworld} & Science laboratory & 1931 & 128 & 200 & Graded $[-100,100]$ ($G{=}100$)\\
AutomationBench~\citep{shepard2026automationbench} & Cross-app APIs & 600 & 100 & 100 & Rubric $[0,1]$ ($G{=}1.0$)\\
\bottomrule
\end{tabular*}
\par\smallskip
\end{table}

\begin{itemize}
\item \textbf{ALFWorld}~\citep{shridhar2021alfworld} requires agents to navigate a home and manipulate objects. They earn a reward of one only for completing the task.
\item \textbf{WebShop}~\citep{yao2022webshop} asks agents to search for products, browse pages and choose attributes. The score reflects how well the purchase matches the request. Success requires an exact match.
\item \textbf{ScienceWorld}~\citep{wang2022scienceworld} gives agents up to 20 steps to complete a science experiment. Intermediate steps earn partial credit, but success requires full completion. An incorrect final answer carries a penalty of $-100$ points.
\item \textbf{AutomationBench (v1.0.6)}~\citep{shepard2026automationbench} gives agents up to 50 turns to complete workflows across applications in six business domains. Training includes 400 complex and 200 simple tasks. Valid and Test contain only held-out complex tasks.
\end{itemize}

\subsection{Baselines}
\label{app:baselines}

On each Qwen3.5 backbone (9B, 27B and 35B-A3B), we compare MemDist with the zero-shot \textbf{Base} model and seven baselines. We group the baselines as in Figure~\ref{fig:para_overview} and Section~\ref{sec:exp_setup}. Each method uses the same backbone for rollouts and for any reflection or hindsight analysis. Base and all methods that update weights run without memory at test time.

\paragraph{Training-Free RSI.}
\begin{itemize}
\item \textbf{MemP}~\citep{fang2025memp} turns past trajectories into procedural instructions and retrieves up to three by semantic similarity. Model weights stay fixed.
\item \textbf{MemRL}~\citep{zhang2026memrl} also keeps the weights fixed. It estimates each memory's utility $Q^{\mathrm{use}}$ by temporal-difference learning and ranks entries by similarity and utility.
\end{itemize}

\paragraph{Agentic Post-Training.}
\begin{itemize}
\item \textbf{RFT}~\citep{yuan2023rft} fine-tunes Base once on all its successful unaided trajectories.
\item \textbf{$\mathbf{ReST}^{\mathbf{EM}}$}~\citep{singh2023restem} repeats this procedure. Each round samples from the previous checkpoint and trains a new student from Base on that round's successes with a fresh optimizer.
\begingroup\rightskip=0pt plus 2.0em\relax
\item \textbf{GRPO}~\citep{shao2024deepseekmath} updates the policy online using advantages estimated within each group of rollouts, without a separate critic.\par
\endgroup
\end{itemize}

\paragraph{Recursive Agentic Post-Training (RAPT).}
\begin{itemize}
\begingroup\rightskip=0pt plus 1.2em\relax
\item \textbf{PMD}~\citep{liu2026pmd} updates procedural memory and policy weights across rollout batches. It distills the memory-assisted teacher's action distribution into a memory-free student online.\par
\endgroup
\item \textbf{SEED}~\citep{wu2026seed} combines online RL with token-level on-policy distillation. The current policy extracts skills in hindsight and uses them to guide the teacher.
\end{itemize}
For a fair comparison, both methods use the current policy wherever the original method relies on a stronger model. In PMD, the current policy updates memory in place of GPT-5.4. In SEED, we start online training from Base and omit the initial SFT stage on GLM-5.2 annotations.

\paragraph{Ablation settings (Section~\ref{sec:exp_ablation}).}
In Table~\ref{tab:exp_components}, \textbf{OPD} replaces offline SFT with online distillation. The student samples rollouts and learns from the frozen teacher's token distributions. \textbf{None (pass@10) + SFT} replaces memory-guided discovery with ten unaided attempts per task and keeps the same offline SFT update.

Table~\ref{tab:exp_data}(b) uses ten attempts from a frozen MemRL teacher on each of 512 ALFWorld tasks. \emph{All attempts} draws from all 5,120 trajectories. \emph{First success} keeps the earliest success on each of the 456 tasks the teacher solves. \emph{First improvement} excludes tasks the parent solved, leaving 238 corrections. To match 298,645 supervised tokens per epoch, we select 202, 284 and 238 whole trajectories from the respective pools. We train all three BF16 students from the same parent for 11 epochs and evaluate each three times.

\subsection{Evaluation and Checkpoint Selection}
\label{app:eval_protocol}

We select models and memory snapshots on Valid alone. Table~\ref{tab:exp_main} reports mean Valid and Test SR and sample standard deviations across three evaluations.

GRPO and SEED select the trained checkpoint with the highest Valid SR. On WebShop, we break ties by mean task score and then by the earlier checkpoint. On AutomationBench, we evaluate both methods every five updates. MemP, MemRL and PMD use mean task score on WebShop and Valid SR elsewhere. MemP and MemRL keep the earliest snapshot with the highest score.

RFT has one trained checkpoint. $\mathrm{ReST}^{\mathrm{EM}}$ stops after two consecutive rounds without a gain in Valid SR and keeps the earliest checkpoint with the highest Valid SR. MemDist uses the last accepted student. We compare the student with the parent using Valid SR on ALFWorld and mean validation score on the other three benchmarks (Appendix~\ref{app:training_configurations}).

\section{Teacher--Student Learning Dynamics}
\label{app:teacher_student}

Figure~\ref{fig:exp_teacher_student} measures cumulative SR gains relative to the parent's first evaluation in each run. This starting value may differ from the separate Base evaluation in Table~\ref{tab:exp_main}. Within each iteration, we reevaluate the parent and compare the teacher and student with it. We use Valid SR for acceptance on ALFWorld and mean validation score on the other benchmarks. On tasks with partial credit, a student can therefore qualify without completing more tasks. We report SR throughout to compare task completion across benchmarks.

\paragraph{Student gains over the teacher.}
The student surpasses its teacher in 10 of 11 accepted updates on ALFWorld, 11 of 15 on WebShop and all 6 on ScienceWorld. The average margins are $+3.4$, $+4.0$ and $+19.8$ Valid SR points, respectively. On AutomationBench, the student wins 3 of 6 comparisons and trails by 0.6 points on average. In the first 9B iteration, the student meets the score threshold with 3.67\% Valid SR, above the parent's 2.33\% and below the teacher's 9.33\%.

\paragraph{Unaided task completion.}
We also track held-out validation tasks that the parent fails on all three attempts and the teacher solves at least once (Section~\ref{sec:exp_analysis}). Across accepted updates, the student solves these tasks without memory in 74.1\% of attempts on ALFWorld, 59.3\% on WebShop, 70.3\% on ScienceWorld and 23.4\% on AutomationBench. Each of the 546 task--update pairs contributes three attempts, giving 1,036 successes in 1,638 attempts (63.2\%). A task can recur across updates. This conditional success rate does not tell us how often the parent would solve the same tasks on a fresh attempt.

\subsection{Discovery, Selection, and Distillation on ALFWorld}
\label{app:md_transfer_study}

\begin{figure}[H]
\centering
\includegraphics[width=\linewidth]{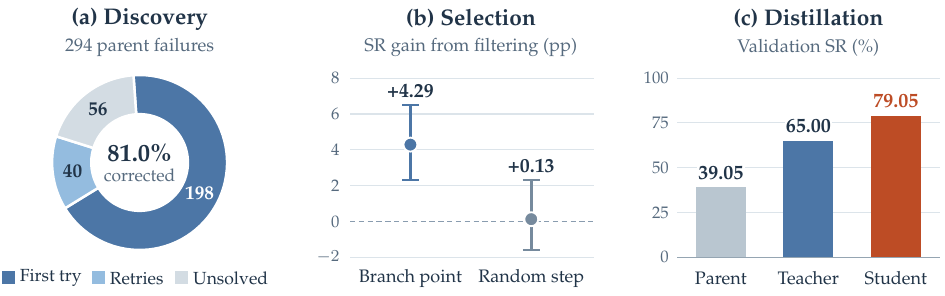}
\caption{One MemDist iteration on ALFWorld-9B. (a) Outcomes of up to ten teacher attempts on each task the parent failed. (b) Gain over the teacher from weighting its actions by success probability at a branch point or a random step. The teacher finishes each episode. Error bars show 95\% bootstrap intervals over 32 training tasks. (c) Each policy makes three attempts on each of 140 validation tasks. Only the teacher uses memory.}
\label{fig:md_transfer_stages}
\end{figure}

We follow one MemDist iteration on ALFWorld-9B (Figure~\ref{fig:md_transfer_stages}). We count the mistakes the teacher corrects, test how selection changes a single decision, and measure how often the student completes an entire task without memory. All three analyses use the same teacher. All student evaluations use the BF16 checkpoint trained for 11 epochs on the 238 corrections in Table~\ref{tab:exp_data}(b).

Brackets give paired 95\% bootstrap intervals. We resample tasks and keep all attempts on each task together. We use 20,000 draws for individual decisions and 30,000 for full episodes. These intervals capture variation across tasks with the checkpoint held fixed.

\paragraph{Discovery.}
The parent fails 294 of 512 training tasks. On its first attempt, the teacher corrects 198 of these failures but misses 8 tasks the parent solved. This gives a net gain of 37.1 SR points (Equation~\eqref{eq:app_paired}). Nine more attempts correct another 40 failures, leaving 56 unsolved. A larger $K$ lets more tasks contribute to SFT (Equation~\eqref{eq:md_retention}), but we still keep only one correction per task.

\paragraph{Selection.}
Of the 294 tasks the parent failed, 83 have both successful and failed teacher attempts. On 82 of these tasks, the teacher received the same hint on all ten attempts. We sample 32 of the 82 tasks uniformly without replacement.

We pair each retained trajectory with a failed attempt. A \emph{branch point} is a step where the attempts take different actions after the same history. We favor noninitial steps, supervised actions, object manipulations and steps with more failed alternatives, breaking ties by the earliest step. We sample a comparison step uniformly from the other noninitial steps of the retained trajectory. Branch points occur earlier on average (step 4.31 vs.\ 9.34), leaving more time to recover.

\paragraph{Single-action interventions.}
At each step we replay the history and sample 32 outputs per policy. We execute each distinct command and let the teacher finish. Later prompts contain only observations and commands, so identical commands share 4--16 fresh continuations. A parsing error triggers \texttt{inventory} and costs one step. We use temperature 1, top-$p$ 1, 512 tokens per decision and at most 30 steps.

To estimate the gain in Equation~\eqref{eq:md_action_gain}, we treat every success as eligible and split the continuations in half. We estimate $\pi_K^+$ by weighting each teacher action's frequency by its success rate in one half and normalizing. We estimate $Q_T$ on the other half, swap halves and average. At one random step, only one half contains a success, so we use it for weighting.

Averaging equally over tasks, reweighting raises estimated SR at branch points from 56.87\% to 61.16\% (Figure~\ref{fig:md_transfer_stages}b). The gain is 4.29 points, compared with 0.13 at random steps, a difference of 4.16 points $[2.22,6.28]$. Replaying the stored command alone changes SR by $-1.20$ points $[-5.59,3.44]$ relative to the teacher.

\paragraph{Action-value variance and selection gain.}
Figure~\ref{fig:md_transfer_stages}(b) gives each task equal weight. To test the identity $V_T(h)A_K(h)=\operatorname{Var}_{\pi_T}Q_T(h,a)$ in Corollary~\ref{cor:md_binary}, we weight each gain by the teacher's success probability $V_T(h)$. We split the continuations for each command into four groups. The first two estimate the gain as above. The other two independently estimate action values. Their covariance under the teacher policy estimates the variance. The weighted gain is 3.43 points and the variance predicts 2.45, a difference of 0.98 points $[-0.87,2.93]$.

\paragraph{Student actions at branch points.}
When the teacher continues after one student action, success rises from 51.16\% with the parent's action to 58.11\%, a gain of 6.95 points $[3.45,10.78]$. The gain over the teacher's action is less certain at 1.24 points $[-3.67,6.50]$.

\paragraph{Distillation.}
Each policy acts throughout the episode on all 140 validation tasks. The parent succeeds in 164 of 420 attempts (39.05\%), the teacher in 273 (65.00\%) and the student in 332 (79.05\%). The teacher gains 25.95 points over the parent. The student gains another 14.05 points $[7.62,20.71]$ over the teacher, for a total gain of 40 points. The 14.05 points estimate $\Delta_k^{\mathrm{net}}-\Lambda_k(\theta)$ in Theorem~\ref{thm:md_selection_transfer}. We cannot estimate the two terms separately from success rates alone.

The parent fails all three attempts on 74 tasks. On the 45 tasks the teacher solves at least once, the student succeeds unaided in 113 of 135 attempts (83.70\%). On the remaining 29, it succeeds in 27 of 87 attempts (31.03\%). The two groups may differ in difficulty.

\newpage
\section{Training Cost and Model Size}
\label{app:cost_model}

\paragraph{Cost accounting.}
We count GPU-hours on eight GPUs from launch until the selected checkpoint or memory snapshot is saved. This includes rollouts, memory construction, reflection, weight updates, checkpoint I/O and intermediate validation. We exclude periods when GPUs are released, later rounds and final testing. RFT and $\mathrm{ReST}^{\mathrm{EM}}$ share their first round.

\paragraph{Time to target.}
For each backbone $N$, we time MemDist from launch through validation of its first student, $T_{\mathrm{MD}}(N)$. For baseline $m$, we measure the time $T_m(N,q)$ to the first checkpoint reaching Valid SR $q$ in its training log (Figure~\ref{fig:baseline_valid_curves}). On WebShop these logs allow action retries (Appendix~\ref{app:baseline_curves}). Elapsed times include interruptions. For interval estimates of times or ratios we use the midpoint. The ratio $\gamma_m(N,q)=T_m(N,q)/T_{\mathrm{MD}}(N)$ compares baseline time with a full iteration, even if the student exceeds $q$. At a common target $q$,
\begin{equation}
\frac{\gamma_m(27\mathrm{B},q)}{\gamma_m(9\mathrm{B},q)} = \frac{T_m(27\mathrm{B},q)/T_m(9\mathrm{B},q)}{T_{\mathrm{MD}}(27\mathrm{B})/T_{\mathrm{MD}}(9\mathrm{B})}.
\label{eq:app_ratio_growth}
\end{equation}
On ALFWorld and WebShop, GRPO and SEED reach the first student's Valid SR on all three backbones. At the same target $q$ set by the 9B student, $\gamma_m$ increases by a factor of $1.60$--$2.54$ from 9B to 27B (Table~\ref{tab:app_time_ratio}b). At the respective 27B and 35B-A3B targets, the baselines take $5.01$--$18.45$ times as long as one MemDist iteration. On ScienceWorld and AutomationBench, neither baseline reaches the 35B-A3B target.

\begin{table}[H]
\centering\small
\setlength{\tabcolsep}{2.5pt}
\caption{First-iteration results and time to reach a validation target. In (a), hours include student validation. In (b), \emph{fixed} uses the 9B target at both sizes and \emph{own} uses the target for that backbone. A ratio $\gamma>1$ means the baseline took longer than one MemDist iteration.}
\label{tab:app_time_ratio}
\begin{tabular}{>{\raggedright\arraybackslash}p{\dimexpr.19\linewidth-2\tabcolsep-.02pt\relax}>{\raggedleft\arraybackslash}p{\dimexpr.14\linewidth-2\tabcolsep-.02pt\relax}>{\raggedleft\arraybackslash}p{\dimexpr.08\linewidth-2\tabcolsep-.02pt\relax}>{\raggedleft\arraybackslash}p{\dimexpr.14\linewidth-2\tabcolsep-.02pt\relax}>{\raggedleft\arraybackslash}p{\dimexpr.08\linewidth-2\tabcolsep-.02pt\relax}>{\raggedleft\arraybackslash}p{\dimexpr.14\linewidth-2\tabcolsep-.02pt\relax}>{\raggedleft\arraybackslash}p{\dimexpr.08\linewidth-2\tabcolsep-.02pt\relax}>{\raggedleft\arraybackslash}p{\dimexpr.15\linewidth-2\tabcolsep-.02pt\relax}}
\toprule
\multicolumn{8}{@{}l}{\textbf{(a) MemDist first iteration}}\\
& \multicolumn{2}{c}{9B} & \multicolumn{2}{c}{35B-A3B} & \multicolumn{2}{c}{27B} & 27B/9B\\[-.4ex]
\cmidrule(lr){2-3}\cmidrule(lr){4-5}\cmidrule(lr){6-7}\cmidrule(lr){8-8}
\rowcolor{mdBand}Benchmark & Valid SR (\%) & Hours & Valid SR (\%) & Hours & Valid SR (\%) & Hours & Time ratio\\
\midrule
ALFWorld & $78.33$ & $2.94$ & $85.71$ & $3.27$ & $89.29$ & $6.91$ & $2.35$\\
WebShop & $28.91$ & $2.58$ & $47.66$ & $2.52$ & $45.31$ & $5.23$ & $2.03$\\
ScienceWorld & $17.71$ & $5.70$ & $52.60$ & \textemdash & $54.69$ & $16.72$ & $2.93$\\
AutomationBench & $3.67$ & $6.20$ & $8.00$ & $5.74$ & $17.33$ & $10.15$ & $1.64$\\
\bottomrule
\end{tabular}
\par\smallskip
\begin{tabular}{>{\raggedright\arraybackslash}p{\dimexpr.19\linewidth-2\tabcolsep-.02pt\relax}>{\raggedright\arraybackslash}p{\dimexpr.15\linewidth-2\tabcolsep-.02pt\relax}>{\raggedright\arraybackslash}p{\dimexpr.16\linewidth-2\tabcolsep-.02pt\relax}>{\raggedleft\arraybackslash}p{\dimexpr.10\linewidth-2\tabcolsep-.02pt\relax}>{\raggedleft\arraybackslash}p{\dimexpr.10\linewidth-2\tabcolsep-.02pt\relax}>{\raggedleft\arraybackslash}p{\dimexpr.10\linewidth-2\tabcolsep-.02pt\relax}>{\raggedleft\arraybackslash}p{\dimexpr.10\linewidth-2\tabcolsep-.02pt\relax}>{\raggedleft\arraybackslash}p{\dimexpr.10\linewidth-2\tabcolsep-.02pt\relax}}
\multicolumn{8}{@{}l}{\textbf{(b) First baseline checkpoint reaching the target and relative time}}\\
 & & & & \multicolumn{2}{c}{GRPO} & \multicolumn{2}{c}{SEED}\\[-.4ex]
\cmidrule(lr){5-6}\cmidrule(lr){7-8}
\rowcolor{mdBand}Benchmark & Backbone & Target & $q$ (\%) & Step & $\gamma$ & Step & $\gamma$\\
\midrule
ALFWorld & 9B & own, fixed & $78.33$ & $60$ & $3.57$ & $95$ & $5.85$\\
 & 27B & fixed & $78.33$ & $35$ & $7.64$ & $40$ & $9.84$\\
 & \multicolumn{3}{l}{Fixed target, $\gamma(27\mathrm{B})/\gamma(9\mathrm{B})$} & & $2.14$ & & $1.68$\\
 & 27B & own & $89.29$ & $75$ & $18.33$ & $70$ & $18.45$\\
 & 35B-A3B & own & $85.71$ & $30$ & $5.19$ & $60$ & $7.91$\\
\midrule
WebShop & 9B & own, fixed & $28.91$ & $30$ & $2.16$ & $20$ & $2.02$\\
 & 27B & fixed & $28.91$ & $15$ & $3.45$ & $25$ & $5.13$\\
 & \multicolumn{3}{l}{Fixed target, $\gamma(27\mathrm{B})/\gamma(9\mathrm{B})$} & & $1.60$ & & $2.54$\\
 & 27B & own & $45.31$ & $25$ & $5.01$ & $45$ & $8.54$\\
 & 35B-A3B & own & $47.66$ & $35$ & $7.90$ & $30$ & $5.21$\\
\bottomrule
\end{tabular}
\par\smallskip
\begin{minipage}{\linewidth}\footnotesize
The dash indicates that the end of the first student evaluation was not recorded for ScienceWorld 35B-A3B.
\end{minipage}
\end{table}

\newpage
\begingroup\rightskip=0pt plus 1.7em\relax
\paragraph{Cost model (Proof of Equation~\eqref{eq:exp_cost_growth}).}
For method $m$ at model size $N$, we distinguish rollout collection, parameter updates and other work such as evaluation and data transfer. We express the cost of each as the amount of work times its unit cost,
\begin{equation}
\mathcal C_m(N)=\sum_{j\in\{\text{collection},\text{update},\text{other}\}}V_{m,j}(N)\,c_j(N),
\label{eq:app_cost_sum}
\end{equation}
where $V_{m,j}(N)$ is the amount of work of type $j$ and $c_j(N)$ is the cost per unit. Relative to $N_0=9\mathrm{B}$, define the unit-cost growth factor $\zeta_j(N)=c_j(N)/c_j(N_0)$ and the 9B cost share $s_{m,j}=V_{m,j}(N_0)c_j(N_0)/\mathcal C_m(N_0)$. In particular, $f_m=s_{m,\mathrm{update}}$.\par
\endgroup

\emph{Cost growth at fixed workload.} Hold $V_{m,j}(N)=V_{m,j}(N_0)$ for each type of work. Suppose the unit cost of updates grows by $\zeta_U(N)$ and the other unit costs grow by $\zeta_R(N)$, with $\zeta_U(N)\geq\zeta_R(N)$. Then $\mathcal C_m(N)/\mathcal C_m(N_0)=(1-f_m)\zeta_R(N)+f_m\zeta_U(N)$. Subtracting the cost growth of MemDist from that of online RL gives Equation~\eqref{eq:exp_cost_growth},
\[
\frac{\mathcal C_{\mathrm{RL}}(N)}{\mathcal C_{\mathrm{RL}}(N_0)}-\frac{\mathcal C_{\mathrm{MD}}(N)}{\mathcal C_{\mathrm{MD}}(N_0)}
=(f_{\mathrm{RL}}-f_{\mathrm{MD}})(\zeta_U(N)-\zeta_R(N))\geq0
\quad\text{whenever }f_{\mathrm{RL}}\geq f_{\mathrm{MD}}.
\]

For a dense model, the forward and backward passes of full-parameter training together cost roughly $6N$ FLOPs per token. Decoding can depend on memory bandwidth and tensor parallelism. Rollouts also incur environment latency independent of model size.

\paragraph{Update costs and GPU memory.}
At 9B, SFT accounts for 11.0\% of MemDist's total GPU-hours on ALFWorld and 6.1\% on WebShop. As models grow, GPU memory can limit the number of examples processed in each update.

MemDist releases the inference engine before SFT. With AdamW at $\beta\approx16$ bytes per parameter, $n_{\mathrm{GPU}}=8$ GPUs with $M_{\mathrm{GPU}}=96$\,GB each can then hold $n_{\mathrm{GPU}}M_{\mathrm{GPU}}/\beta=48$B parameters before activations. In online RL, the engine occupies a fraction $\phi$ of each GPU, reducing capacity to $N_c=(1-\phi)n_{\mathrm{GPU}}M_{\mathrm{GPU}}/\beta$ (Table~\ref{tab:app_cost_configs}). At 27B and 35B-A3B, we reduce the microbatch from eight to one and offload training state to the CPU.

\begin{table}[ht]
\centering\small
\setlength{\tabcolsep}{5pt}
\caption{GPU memory during online RL updates. The inference engine occupies a fraction $\phi$ of each GPU. The estimated capacity $N_c=(1-\phi)\,n_{\mathrm{GPU}}M_{\mathrm{GPU}}/\beta$ excludes activations. With eight 96\,GB GPUs and $\beta\approx16$ bytes per parameter, releasing the engine before SFT raises this capacity to 48B.}
\label{tab:app_cost_configs}
\begin{tabular}{@{}lcccc@{}}
\toprule\rowcolor{mdBand}
Backbone & $\phi$ & Micro-batch per GPU & Offloaded state & $N_c$ (B)\\
\midrule
9B & $0.55$ & $8$ & none & $21.6$\\
27B & $0.42$--$0.50$ & $1$ & optimizer, reference model & $24.0$--$27.8$\\
35B-A3B & $0.22$--$0.32$ & $1$ & parameters, optimizer, reference model & $32.6$--$37.4$\\
\bottomrule
\end{tabular}
\end{table}

\section{Score and Task Success on ScienceWorld}
\label{app:score_sr}

ScienceWorld gives an agent 20 steps to complete a task. It awards partial credit for intermediate goals. An incorrect final answer can bring the score to $-100$, while an agent that runs out of steps keeps its partial score. Every success earns $100$ points. For success rate $p<1$ and mean score $\bar s$, the mean score on failures is $(\bar s-100p)/(1-p)$.

\definecolor{mdAppAccent}{HTML}{B8431B}
\newcommand{\mdAppResult}[1]{{\leavevmode\color{mdAppAccent}\bfseries\boldmath #1}}
\newcommand{\mdAppResultCell}[1]{\cellcolor{mdHighlight}\mdAppResult{#1}}
\begin{table}[!htbp]
\centering\small
\setlength{\tabcolsep}{6pt}
\caption{ScienceWorld Test results for the checkpoints in Table~\ref{tab:exp_main}. Test SR and environment score are the mean $\pm$ std across three evaluations of 200 tasks. The last column averages scores on failed episodes.}
\label{tab:app_sw_decomp}
\begin{tabular}{@{}llrrr@{}}
\toprule\rowcolor{mdBand}
Backbone & Method & Test SR (\%) & Mean score & Score on failures\\
\midrule
9B & GRPO & $35.17 \pm 0.29$ & $38.82 \pm 1.21$ & $5.63$\\
9B & \mdAppResultCell{MemDist} & \mdAppResultCell{$45.83 \pm 1.26$} & \mdAppResultCell{$43.31 \pm 3.96$} & \mdAppResultCell{$-4.66$}\\
\midrule
27B & GRPO & $35.33 \pm 0.76$ & $74.76 \pm 1.04$ & $60.96$\\
27B & \mdAppResultCell{MemDist} & \mdAppResultCell{$68.67 \pm 1.76$} & \mdAppResultCell{$64.70 \pm 5.39$} & \mdAppResultCell{$-12.68$}\\
\midrule
35B-A3B & GRPO & $37.67 \pm 1.04$ & $71.62 \pm 0.03$ & $54.47$\\
35B-A3B & \mdAppResultCell{MemDist} & \mdAppResultCell{$61.00 \pm 1.73$} & \mdAppResultCell{$49.94 \pm 2.37$} & \mdAppResultCell{$-28.37$}\\
\bottomrule
\end{tabular}
\end{table}

At 27B and 35B-A3B, GRPO earns a higher mean score than MemDist but completes fewer tasks (Table~\ref{tab:app_sw_decomp}). At 9B, MemDist leads on both metrics. Failed episodes help explain the difference. At 27B, GRPO still earns 60.96 points on average when it fails. MemDist's negative mean scores on failures are consistent with the $-100$ penalty for incorrect answers.

\subsection{Reflection and Partial-Credit Stalling}
\label{app:sw_cases}

\begin{figure}[H]
\centering
\includegraphics[width=\linewidth]{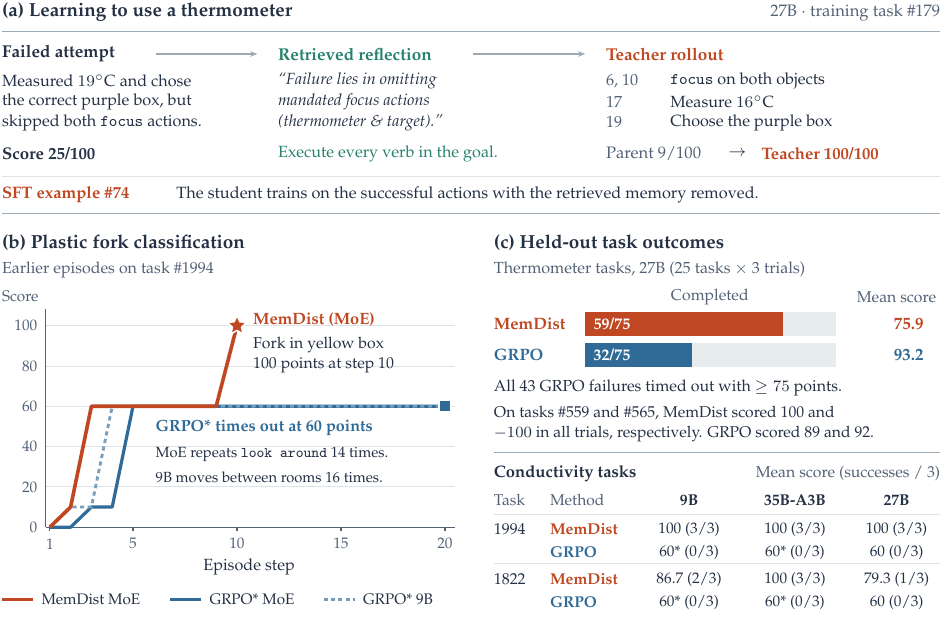}
\caption{\textbf{ScienceWorld examples.} (a) A stored reflection guides the 27B teacher on a thermometer task. (b) Two earlier GRPO runs stall at 60 points on a conductivity task. (c) Test results for both task types. Asterisks identify earlier GRPO checkpoints selected by score at updates 50 (9B) and 95 (35B-A3B).}
\label{fig:app_case_study}
\end{figure}

Figure~\ref{fig:app_case_study} shows how a reflection helps the teacher correct a mistake during training. We then examine how the student and GRPO handle related tasks on Test.

\paragraph{Thermometer tasks at 27B.}
On training task \texttt{sciworld\_179}, the agent measures the substance and places it in the correct box. It earns only partial credit because it omits both required \texttt{focus} actions. The stored reflection identifies these omissions. With this hint, the frozen teacher takes both actions, measures the temperature and completes the task. We use the resulting trajectory for SFT after removing the hint.

On held-out thermometer tasks, the 27B student in Table~\ref{tab:exp_main} succeeds in 59 of 75 trials. It solves \texttt{sciworld\_559} on all three attempts but fails all three on \texttt{sciworld\_565}, scoring $-100$ each time. GRPO completes 32 of the same 75 trials. Each of the 43 failures earns at least 75 points before the episode times out at step 20.

\paragraph{Conductivity tests across model sizes.}
On \texttt{sciworld\_1994}, the agent must classify a plastic fork by conductivity. MemDist succeeds on every attempt at all three sizes. The 27B GRPO checkpoint in Table~\ref{tab:exp_main} reaches 60 points and times out on every attempt. Earlier GRPO checkpoints selected by score at 9B and 35B-A3B show how this can happen (Figure~\ref{fig:app_case_study}b). After earning 60 points with \texttt{focus}, the 9B model moves between rooms and the 35B-A3B model repeats \texttt{look around}. Neither places the fork before time runs out. In the MemDist example, the agent finishes by placing the fork in the correct box.

\section{Training Configurations by Method}
\label{app:training_configurations}

Table~\ref{tab:app_method_configs} gives the number of training rounds, tasks and rollouts for each method.

\begin{table}[H]
\centering\small
\setlength{\tabcolsep}{4pt}
\renewcommand{\arraystretch}{1.09}
\caption{Training schedules for the backbones in Table~\ref{tab:exp_main}. A rollout group comprises trajectories sampled for the same task in one online update.}
\label{tab:app_method_configs}
\begin{tabular*}{\linewidth}{@{\extracolsep{\fill}}llrl@{}}
\toprule
\textbf{Method} & \textbf{Training schedule} & \textbf{Tasks/round} & \textbf{Rollouts/task}\\
\midrule
\multicolumn{4}{@{}l}{\textit{ALFWorld, WebShop, and ScienceWorld}}\\
Base & Evaluation only & --- & ---\\
MemP & 8 memory rounds & 512 & 1 per round\\
MemRL & 8 memory rounds & 512 & 1 per round\\
\midrule
RFT & 1 round $\times$ 5 epochs & 512 & 10\\
$\mathrm{ReST}^{\mathrm{EM}}$ & Up to 5 rounds $\times$ 5 epochs & 512 & 10\\
PMD & 20 rollout batches & 16 & Group of 8\\
GRPO & 100 online updates & 16 & Group of 8\\
SEED & 100 online updates & 16 & Group of 8\\
\textbf{MemDist} & Up to 10 outer iterations & 512 & 1 parent + $\leq$10 teacher\\
\midrule
\multicolumn{4}{@{}l}{\textit{AutomationBench}}\\
MemP and MemRL & Up to 8 memory rounds & 512 & 1 per round\\
RFT & 1 round $\times$ 5 epochs & 128 & 10\\
$\mathrm{ReST}^{\mathrm{EM}}$ & Up to 5 rounds $\times$ 5 epochs & 128 & 10\\
PMD & Up to 20 rollout batches & 8 & Group of 8\\
GRPO and SEED & Up to 100 outer updates & 8 & Group of 8\\
\textbf{MemDist} & Up to 10 outer iterations & 128 & 1 parent + $\leq$5 teacher\\
\bottomrule
\end{tabular*}
\end{table}

\paragraph{ALFWorld, WebShop, and ScienceWorld.}
Episodes last up to 30 steps on ALFWorld, 15 on WebShop and 20 on ScienceWorld. MemP and MemRL revisit the same 512 training tasks each round and retrieve up to three memories. RFT and $\mathrm{ReST}^{\mathrm{EM}}$ train from Base on all successes each round with a global batch size of 8, a learning rate of $4\times10^{-6}$ and a sequence limit of 4,096 tokens. Their rollout temperature is 1.0 on ALFWorld and 0.4 on WebShop.

GRPO and SEED use an actor learning rate of $10^{-6}$ and temperatures of 1.0 for training and 0.4 for evaluation. Each update uses one PPO epoch with a clip ratio of 0.2, a KL coefficient of 0.01 and an entropy coefficient of 0.001. SEED weights its on-policy distillation loss by 0.01. PMD takes one optimizer step per minibatch of decisions, totaling 121--224 steps on ALFWorld and 281--445 on WebShop across backbones. Its best checkpoint occurs by batch 15 in eight of nine settings and at batch 20 on ScienceWorld-27B.

MemDist keeps the first valid trajectory that improves on the parent and meets the task's return threshold. We require full success on ALFWorld and at least 75 points on ScienceWorld. On WebShop the threshold is 0.75 for 35B-A3B and 1.0 for 9B and 27B. For validation on ScienceWorld we average the rescaled scores $(G+100)/200$. We store SFT parameters in FP32 on ScienceWorld and BF16 elsewhere. SFT uses batches of 8 and sequence limits of 4,096 tokens on ALFWorld and WebShop and 16,384 on ScienceWorld (see Table~\ref{tab:md_schedule} for the validation schedule).

\paragraph{AutomationBench.}
MemDist keeps improvements with a rubric score of at least 0.75. We train the student with a learning rate of $10^{-5}$ and a sequence limit of 131,072 tokens. Both teacher and student must close at least 5\% of the parent's remaining validation score gap.

GRPO and SEED use an actor learning rate of $10^{-6}$, one PPO epoch per update, a global minibatch of 64 and one decision per GPU per microbatch. During training each invalid decision incurs a penalty of $0.1$. GRPO-9B applies it per decision and normalizes advantages within each task. All other GRPO and SEED runs accumulate penalties over the trajectory. Evaluation uses the original rubric. PMD uses the same rollout group size and actor learning rates of $2\times10^{-7}$, $10^{-6}$ and $10^{-6}$ for 9B, 35B-A3B and 27B, respectively. It computes reverse KL over the student's top 100 tokens and the remaining probability mass, clipping importance weights at 2.

\subsection{GRPO and SEED Validation Curves}
\label{app:baseline_curves}

\begin{figure}[H]
\centering
\includegraphics[width=\linewidth]{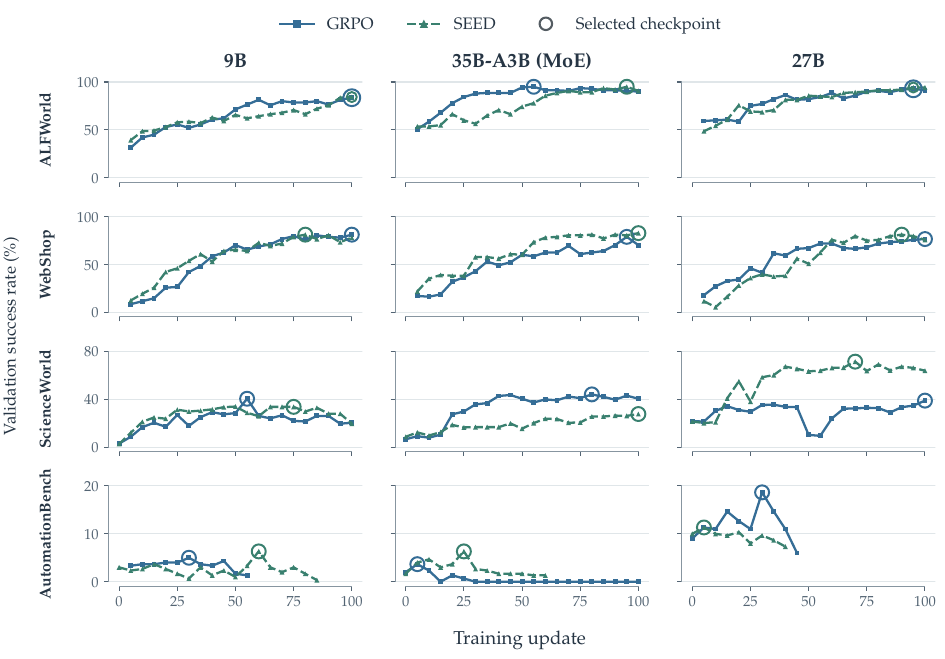}
\caption{GRPO and SEED validation success rates by rollout update. Rings mark the checkpoints used in Table~\ref{tab:exp_main}. Each benchmark uses a common vertical scale across backbones.}
\label{fig:baseline_valid_curves}
\end{figure}

Figure~\ref{fig:baseline_valid_curves} tracks Valid SR during GRPO and SEED training. At the selected checkpoints, the training logs and the mean of three independent evaluations in Table~\ref{tab:exp_main} agree within 3.57 points on ALFWorld and 1.30 on ScienceWorld. Both improve at all sizes on ALFWorld. On ScienceWorld both decline late at 9B, but GRPO-27B and SEED-35B-A3B peak at the end.

On WebShop, all six curves rise overall, but several checkpoints score lower when evaluated again. On AutomationBench, all six runs end below their peak Valid SR. The curves and Table~\ref{tab:exp_main} use the same validation runs on AutomationBench.

\paragraph{Action retries on WebShop.}
At update~80, the same SEED-9B checkpoint achieves 81.25\% Valid SR during training and 63.80\% on reevaluation (Table~\ref{tab:exp_main}). On ALFWorld and ScienceWorld, both evaluations let the agent try again after a malformed action. On WebShop, GRPO and SEED can retry during training. For Table~\ref{tab:exp_main}, we keep each method's output format but apply the same rule to GRPO, SEED and MemDist. The first unparseable action ends the episode in failure. A well-formed click on an unavailable item costs one turn under either rule.

To isolate the effect of retries, we keep the checkpoints and tasks fixed (Table~\ref{tab:app_webshop_retries}). At the first parsing error, we resume the episode from the same page with its previous actions intact. Each error consumes one of the original 15 turns. All other outcomes stay fixed.

\begin{table}[H]
\centering\fontsize{9.5}{11.6}\selectfont
\setlength{\tabcolsep}{5.4pt}
\renewcommand{\arraystretch}{1.34}
\newcommand{\wsSR}[3][mdSlate]{#2\,{\color{#1}$\pm$\,#3}}
\caption{WebShop SR (\%) with and without retries. \emph{Curve} gives Valid SR at the selected update in Figure~\ref{fig:baseline_valid_curves}. \emph{Strict} (Table~\ref{tab:exp_main}) and \emph{Retry} report mean $\pm$ std over three evaluations. $\Delta$ is the gain from retries in percentage points, computed before rounding.}
\label{tab:app_webshop_retries}
\begin{tabular}{llrccrccr}
\toprule
& & \multicolumn{4}{c}{\textbf{Valid}} & \multicolumn{3}{c}{\textbf{Test}}\\
\cmidrule(lr){3-6}\cmidrule(lr){7-9}
\rowcolor{mdBand}Backbone & Method & Curve & Strict & Retry & $\Delta$ & Strict & Retry & $\Delta$\\
\midrule
9B & GRPO & 81.25 & \wsSR{78.39}{0.90} & \wsSR{79.17}{1.63} & +0.78 & \wsSR{58.10}{2.12} & \wsSR{58.41}{2.65} & +0.31\\
 & SEED & 81.25 & \wsSR{63.80}{3.93} & \wsSR{77.60}{1.97} & +13.80 & \wsSR{52.60}{2.31} & \wsSR{59.94}{2.31} & +7.34\\
 & \mdAppResultCell{MemDist} & \cellcolor{mdHighlight}\textemdash & \mdAppResultCell{\wsSR[mdAppAccent]{65.10}{1.63}} & \mdAppResultCell{\wsSR[mdAppAccent]{65.10}{1.63}} & \mdAppResultCell{0.00} & \mdAppResultCell{\wsSR[mdAppAccent]{67.58}{1.40}} & \mdAppResultCell{\wsSR[mdAppAccent]{67.58}{1.40}} & \mdAppResultCell{0.00}\\
\midrule
35B-A3B & GRPO & 78.91 & \wsSR{66.67}{3.85} & \wsSR{71.61}{2.26} & +4.95 & \wsSR{62.69}{2.31} & \wsSR{63.61}{3.22} & +0.92\\
 & SEED & 82.81 & \wsSR{76.56}{2.07} & \wsSR{82.81}{1.35} & +6.25 & \wsSR{57.80}{0.92} & \wsSR{63.00}{2.80} & +5.20\\
 & \mdAppResultCell{MemDist} & \cellcolor{mdHighlight}\textemdash & \mdAppResultCell{\wsSR[mdAppAccent]{77.08}{2.26}} & \mdAppResultCell{\wsSR[mdAppAccent]{77.34}{2.07}} & \mdAppResultCell{+0.26} & \mdAppResultCell{\wsSR[mdAppAccent]{60.24}{1.91}} & \mdAppResultCell{\wsSR[mdAppAccent]{61.16}{1.91}} & \mdAppResultCell{+0.92}\\
\midrule
27B & GRPO & 76.56 & \wsSR{75.52}{1.97} & \wsSR{75.52}{1.97} & 0.00 & \wsSR{58.10}{2.80} & \wsSR{58.72}{2.43} & +0.61\\
 & SEED & 81.25 & \wsSR{80.47}{1.35} & \wsSR{82.03}{0.78} & +1.56 & \wsSR{50.46}{1.59} & \wsSR{53.52}{0.53} & +3.06\\
 & \mdAppResultCell{MemDist} & \cellcolor{mdHighlight}\textemdash & \mdAppResultCell{\wsSR[mdAppAccent]{78.39}{0.45}} & \mdAppResultCell{\wsSR[mdAppAccent]{78.65}{0.45}} & \mdAppResultCell{+0.26} & \mdAppResultCell{\wsSR[mdAppAccent]{64.53}{3.22}} & \mdAppResultCell{\wsSR[mdAppAccent]{64.53}{3.22}} & \mdAppResultCell{0.00}\\
\bottomrule
\end{tabular}
\end{table}

SEED benefits most from retries. On 9B, a parsing error ends 76 of its 384 validation episodes, compared with 4 for GRPO and 12 for MemDist. SEED reaches the \mbox{512-token} limit in 75 of the 76 cases. Allowing one retry per episode raises Valid SR from 63.80\% to 72.40\%. Allowing retries throughout the episode recovers 53 failures and raises Valid SR to 77.60\%. The gap with the training curve narrows from 17.45 to 3.65 points.

At 35B-A3B, GRPO omits the closing bracket in the command to open the next page in 48 of the 53 validation episodes with a parsing error. Retries recover 19 episodes. A gap of 7.29 points remains between the training curve and reevaluation. The evaluations use different rollouts, so their scores can still differ. Table~\ref{tab:app_time_ratio}(b) uses the training curves to measure time to target.

Averaged across backbones, retries raise Test SR by 5.20 points for SEED, 0.61 for GRPO and 0.31 for MemDist. With retries, SEED overtakes MemDist on 35B-A3B. Under both rules, MemDist leads on 9B and 27B and GRPO leads on 35B-A3B.

\paragraph{Early stopping on AutomationBench.}
We evaluated each run every five updates and used the checkpoint with the highest Valid SR for Test. We stopped three runs after sustained declines without a fixed patience threshold. For GRPO-9B, Valid SR fell from 5.00\% at update~30 to 1.33\% at update~55, when we stopped training. We stopped SEED at update~60 on 35B-A3B and update~40 on 27B. The best checkpoints occurred at updates 25 and 5, respectively.

Two runs ended early for other reasons. SEED-9B exceeded the context window at update~87 and GRPO-27B ran out of GPU memory at update~48. Their last complete validations occurred at updates 85 and 45, respectively. GRPO on 35B-A3B completed all 100 updates, but Valid SR stayed at zero from update~30 onward.

\end{document}